\documentclass[10pt,twocolumn,letterpaper]{article}

\usepackage{cvpr}              
\usepackage{booktabs}
\usepackage{graphicx}
\usepackage{multirow}
\usepackage[table]{xcolor}
\definecolor{ourslavender}{RGB}{243,237,249}
\usepackage{xcolor}
\usepackage{colortbl}
\usepackage{tabularx}

\definecolor{ourslavender}{RGB}{243,237,249}
\definecolor{BestPurple}{HTML}{70549B}
\definecolor{SecondPurple}{HTML}{E8DFF2}
\definecolor{AvgGray}{HTML}{EEEEEE}

\definecolor{cvprblue}{rgb}{0.21,0.49,0.74}
\usepackage[pagebackref,breaklinks,colorlinks,allcolors=cvprblue]{hyperref}

\def\confName{CVPR}
\def\confYear{2027}

\title{GraphWorld: Motion-Attributed Relational Graphs for 4D Occupancy Forecasting} 

\author{
Guangfa Wang$^{1}$ \quad
Wenxuan Fang$^{1}$ \quad
Zhiqiang Yan$^{2}$ \quad
Jiangwei Weng$^{1}$ \quad
Jun Li$^{1*}$ \\[2pt]
$^{1}$Nanjing University of Science and Technology \qquad
$^{2}$National University of Singapore
}

\begin{document}
\maketitle

\begin{abstract}
    Forecasting future semantic occupancy provides a structured
    representation of scene evolution for autonomous driving.
    However, existing forecasts often exhibit structural
    inconsistencies, including fragmentation within instances
    and spurious connections between instances, alongside
    positional drift. 
    To alleviate these limitations, we propose GraphWorld, a 4D occupancy forecasting framework
    that learns a Motion-Attributed Relational Graph (MARG)
    to jointly model local motions and instance associations.
    To infer this graph, we introduce Iterative Motion--Relation Update (IMAU), which uses historical observations
    to alternately update instance associations from motion
    discrepancies and correct motions using the inferred
    relations.
    We further introduce Instance Structure and Recovery (ISR),
    a metric group comprising Connected Recovery (CR) and
    Separated Recovery (SR), to jointly evaluate instance recovery, within-instance connectivity, and inter-instance separation, complementing
    voxel-level overlap metrics.
    Extensive experiments on Occ3D-nuScenes with GT occupancy inputs and
    GT ego trajectories demonstrate GraphWorld achieves relative improvements
    of 11.62\% in mIoU and 14.74\% in IoU over GAST, alongside
    relative gains of 7.87\% in CR and 31.33\% in SR.
\end{abstract}

\begin{figure}[h]
    \centering
    \includegraphics[width=0.48\textwidth]{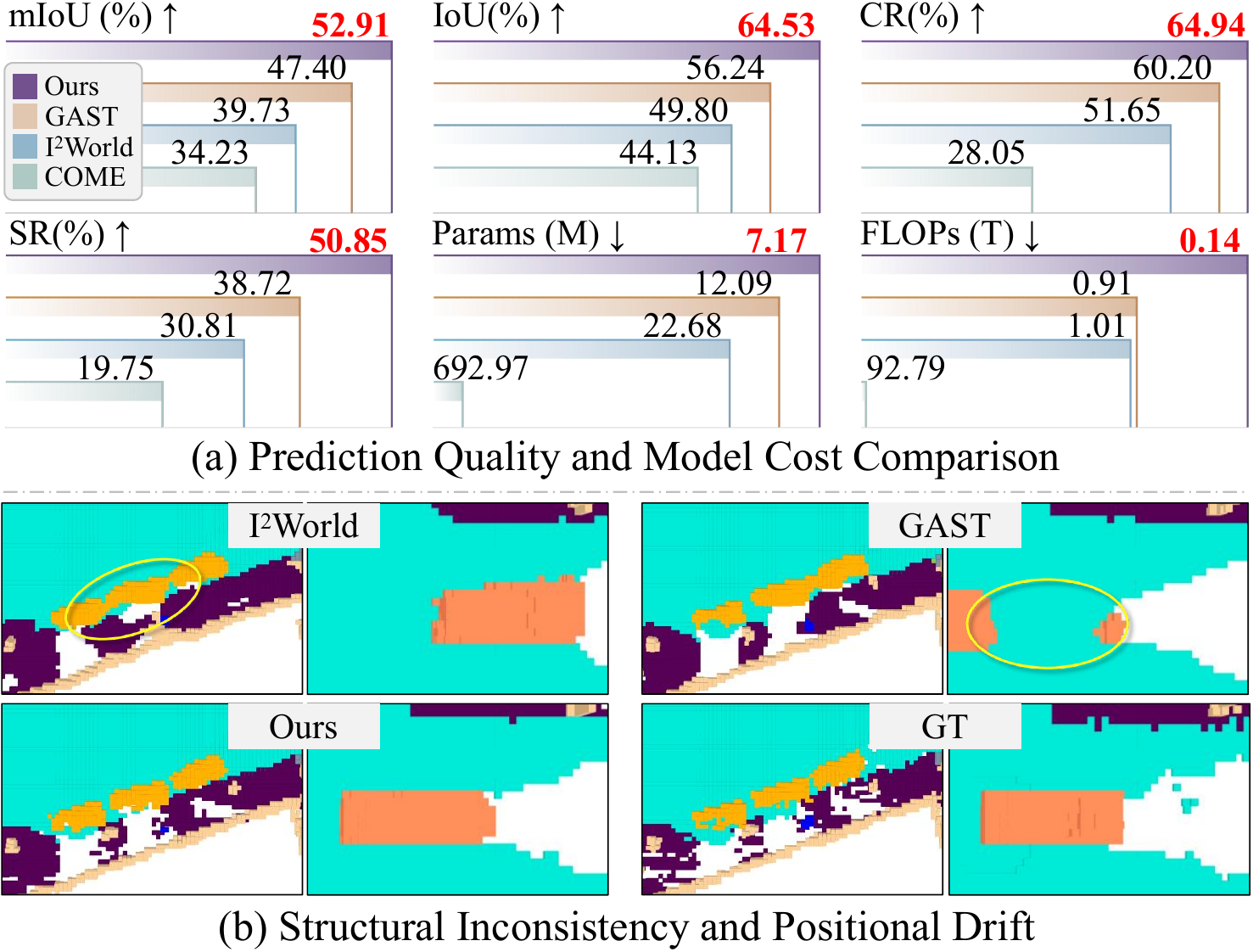}
    \caption{\textbf{Prediction quality, model cost, and qualitative comparisons.}
    \textbf{(a)} Our method achieves higher occupancy accuracy
    (mIoU and IoU) and instance recovery scores (CR and SR)
    with fewer parameters and FLOPs than the compared methods.
    \textbf{(b)} Bird's-eye-view comparisons highlight structural
    inconsistencies and positional drift in baseline predictions,
    marked by yellow ellipses. Our method mitigates these errors,
    yielding more coherent instance structures and more accurate
    object positions.}
    \vskip -0.1in
    \label{fig:Performance}
\end{figure}

\section{Introduction}
Occupancy world models predict future 3D scene geometry and semantics
from historical observations as a sequence of semantic occupancy
grids~\cite{ECCV2024_occworld,AAAI2025_Occworld,ICCV2025_I2World,NeurIPS2026_COME,ECCV2026_GAST}.
These forecasts support motion
planning~\cite{ArXiv2024_DFITOccworld,AAAI2025_Occworld,CVPR2026_GenieDrive},
collision risk assessment~\cite{CVPR2023_UniAD,ECCV22_STP3,ICLR26_VADV2},
and driving scenario simulation~\cite{CVPR2023_unisim,eccv2024_neuroncap,CVPR2025_DrivingSphere,ArXiv2026_OccSim}
by describing how occupied space evolves over time.
Accurate occupancy forecasting therefore provides a foundation
for anticipatory driving decisions in dynamic environments.

Existing occupancy world models have explored discrete scene
tokens~\cite{ECCV2024_occworld,TIP2026_occsora,Arxiv2024_occllama,RAL2026_OccTENS},
continuous latent
features~\cite{ArXiv2024_DOME,NeurIPS2026_COME,ICCV2025_I2World,ECCV2026_GAST},
and implicit occupancy
fields~\cite{CVPR2024_uno,CVPR2025_dio,CVPR2023_implicitO}
to model the spatial structure and temporal evolution of driving scenes.
Despite these advances, existing forecasts remain
susceptible to fragmentation within instances,
spurious connections between instances, and positional drift.
First, neighboring objects of the same class often share similar
local geometric and semantic features, making instance membership
ambiguous and leaving predictions prone to spurious connections
between distinct instances, as illustrated by the merged objects
predicted by $I^2$-World~\cite{ICCV2025_I2World}
in Fig.~\ref{fig:Performance}(b), left.
Second, errors in estimating overall object displacement
can cause positional drift, while inconsistent motion
estimates across different parts of an object can disrupt
its geometric coherence and lead to fragmentation.
Such fragmentation is illustrated by the predictions
of GAST~\cite{ECCV2026_GAST} in the right panel of
Fig.~\ref{fig:Performance}(b).

\begin{figure}[t]
    \centering
    \includegraphics[width=0.98\linewidth]{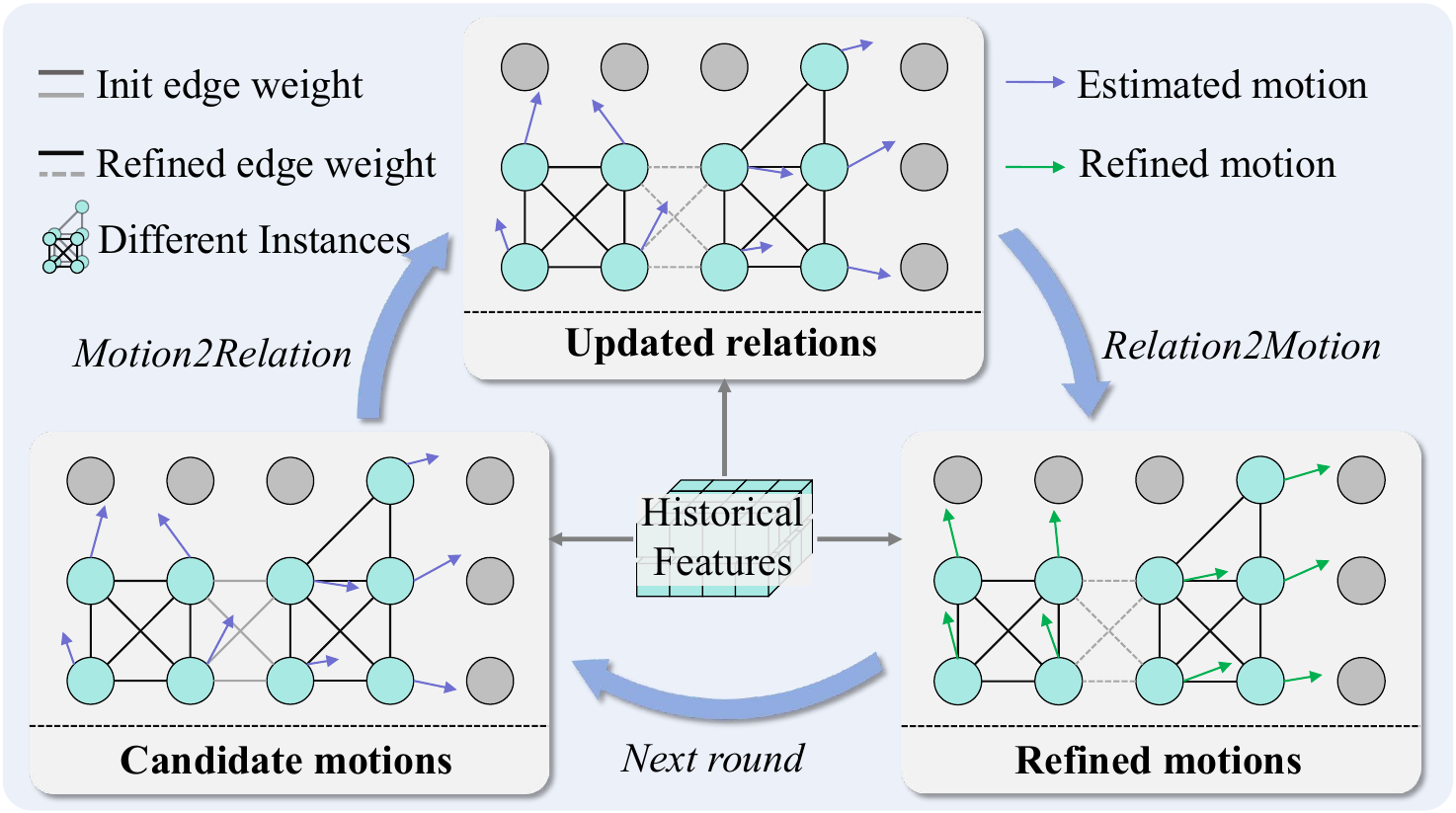}
    \caption{\textbf{Iterative interaction between motion and relations.}
    Guided by historical features, Motion-to-Relation uses motion discrepancies to update relations between
    nodes, while Relation-to-Motion uses the updated
    relations to correct node motions.
    }
    \vskip -0.1in
    \label{fig:imru}
\end{figure}

To alleviate these limitations, we propose \textbf{GraphWorld},
a 4D occupancy forecasting framework that learns a
Motion-Attributed Relational Graph (MARG) to jointly model
local motions and instance relations.
MARG represents semantic pillars as nodes carrying motion
estimates and their pairwise relations as weighted edges.
To update its motion and relation attributes, we introduce Iterative Motion--Relation Update (IMRU), which progressively updates node
motions and edge relations through bidirectional information
exchange guided by historical observations, as illustrated
in Fig.~\ref{fig:imru}.
Specifically, motion discrepancies provide cues for updating
instance relations, helping distinguish neighboring
instances with similar geometry and semantics.
In turn, the inferred relations guide motion correction
through weighted neighborhood aggregation and local rigid
fitting, promoting coherent motion within instances while
limiting interference between distinct instances.
The corrected motions inform relation estimation, enabling the joint update of motions and relations over successive rounds.
The resulting graph guides source geometry transport
to produce structurally coherent and spatially accurate
future occupancy predictions.

Since voxel-level overlap metrics do not explicitly characterize
within-instance connectivity and inter-instance separation,
we further introduce Instance Structure and Recovery (ISR),
a metric group comprising Connected Recovery (CR) and
Separated Recovery (SR), to evaluate these structural
properties together with instance recovery.

Our main contributions are as follows:
\begin{itemize}
    \item We propose \textbf{GraphWorld}, a 4D occupancy forecasting
    framework that learns a Motion-Attributed Relational Graph
    (MARG) through Iterative Motion--Relation Update (IMRU),
    jointly updating motions and instance relations to improve
    structural coherence and spatial accuracy in future occupancy
    predictions.

    \item We introduce Instance Structure and Recovery (ISR),
    a metric group comprising Connected Recovery (CR) and
    Separated Recovery (SR), to jointly evaluate instance recovery,
    within-instance connectivity, and inter-instance separation,
    complementing conventional voxel-level overlap metrics.

    \item Experiments on Occ3D-nuScenes with GT occupancy inputs
    and GT ego trajectories show that \textbf{GraphWorld}
    achieves relative improvements of 11.62\% in mIoU
    and 14.74\% in IoU over GAST, alongside relative gains
    of 7.87\% in CR and 31.33\% in SR,
    while requiring fewer parameters and FLOPs.
\end{itemize}

\section{Related Work}
\label{sec:relatedwork}

\noindent
\textbf{Occupancy World Models.}
Discrete-token-based methods encode occupancy grids into
discrete tokens using learned codebooks for autoregressive
forecasting and multimodal sequence modeling~\cite{ECCV2024_occworld,ICRA2025_occLLM,SPL2026_cascadeocc}.
Continuous-latent methods represent occupancy in compact
continuous latent spaces for diffusion-based generation
or temporal feature prediction~\cite{ArXiv2024_DOME,CVPR2025_Uniscene,CVPR2026_GenieDrive}.
Implicit-field methods predict occupancy at continuous
spatial and temporal coordinates, supporting scene
completion and forecasting~\cite{CVPR2024_uno,CVPR2025_dio}.
While these approaches explore different representations
for occupancy generation and forecasting, GraphWorld
learns a Motion-Attributed Relational Graph that explicitly represents local motions and instance
relations. Their iterative interaction guides geometry
transport to improve structural coherence and positional
accuracy in future occupancy predictions.

\noindent
\textbf{Motion and Structure Modeling.}
Occupancy flow describes the motion and temporal correspondence of occupied regions
across time~\cite{RAL2022_OFF,CVPR2023_implicitO,CVPR2024_cam4docc,CVPR2025_EfficientOCF}.
Flow-based decoupled voxel-warping methods propagate
dynamic occupancy using predicted flow and transform
static regions according to ego-motion~\cite{ArXiv2024_DFITOccworld,arXiv24_d2world}.
Spatial constraints complement motion modeling through cross-frame
geometric alignment and scene-centric conditioning for feature
propagation and occupancy
generation~\cite{ECCV2026_GAST,NeurIPS2026_COME}.
At the instance level, decomposable representations distinguish
individual objects and support the modeling of their shapes and
motions~\cite{CVPR2025_dio}.
While prior work incorporates motion and spatial structure
into forecasting, GraphWorld explicitly couples motion
estimation with instance relation inference through
Iterative Motion--Relation Update (IMRU).
Motion discrepancies inform relation updates, while
the inferred relations guide motion correction through
weighted neighborhood aggregation and local rigid fitting.

\begin{figure*}[t]
    \centering
    \includegraphics[width=0.97\textwidth]{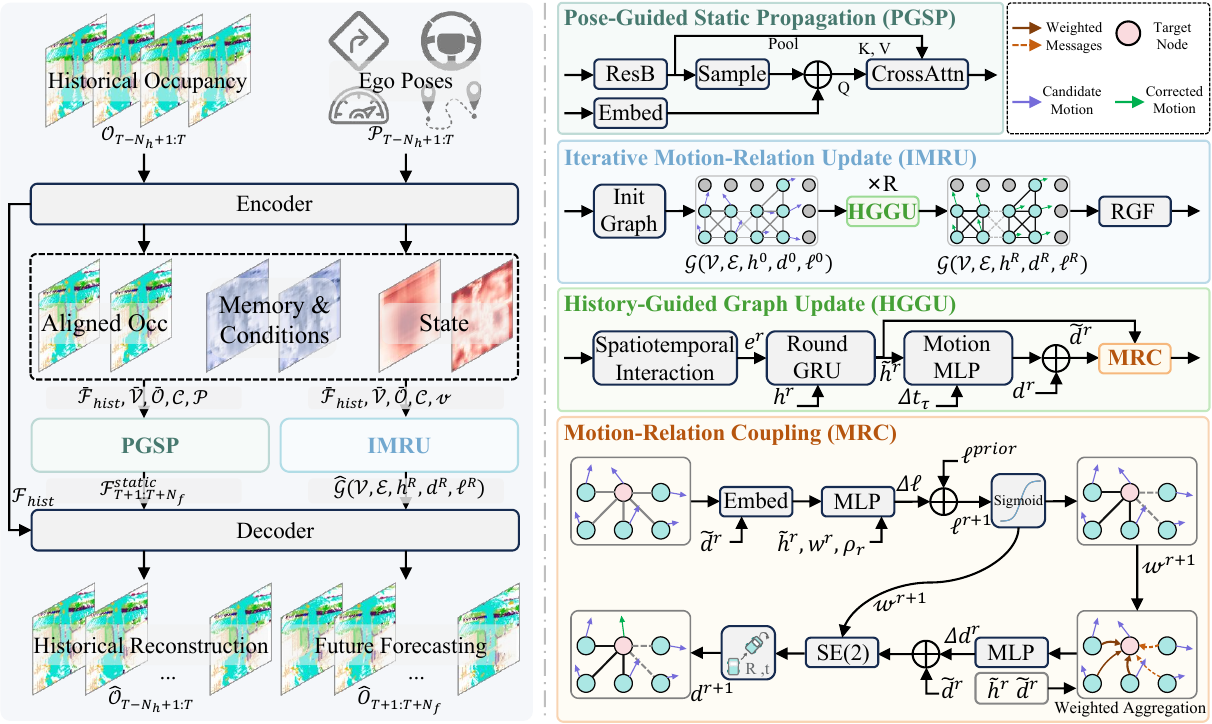}
    \caption{\textbf{Overall architecture of GraphWorld.} The encoder extracts historical features and initializes motion estimates. PGSP propagates static scene features into future ego frames, while IMRU jointly updates instance relations and node motions to guide geometry transport. A shared decoder produces historical and future occupancy.}
    \vskip -0.1in
    \label{fig:overview}
\end{figure*}

\noindent
\textbf{Evaluation of Occupancy Predictions.}
Geometric IoU and semantic mIoU measure voxel-level agreement
but do not explicitly characterize within-instance connectivity
and inter-instance separation~\cite{NeurIPS2023_occ3d,ECCV2024_occworld}.
Existing evaluations extend beyond aggregate overlap to assess
instance-level occupancy accuracy, panoptic quality, and temporal
shape consistency~\cite{CVPR2025_dio,CVPR2024_pasco,ICCV2025_uniocc}.
Connected-component analysis also assesses spatial continuity
in occupancy annotations~\cite{arxiv2026_panobench}.
Nevertheless, for forecasts represented solely as semantic occupancy
grids, apparent instance separation may result from incomplete
instance recovery, while similar numbers of correctly recovered
voxels can exhibit different degrees of fragmentation.
Using ground-truth instances as a shared reference, ISR evaluates
recovery and within-instance connectivity through Connected Recovery
(CR), and the joint recovery and separation of neighboring instances
through Separated Recovery (SR).
These metrics complement voxel-level overlap evaluation without
requiring predicted instance identities.

\section{Method}

Given historical semantic occupancy grids
$\mathcal{O}_{T-N_h+1:T}$ and their corresponding ego-poses
$\mathcal{P}_{T-N_h+1:T}$, GraphWorld forecasts future
occupancy $\hat{\mathcal{O}}_{T+1:T+N_f}$, where $N_h$
and $N_f$ denote the numbers of historical and future
frames, respectively.
As illustrated in Fig.~\ref{fig:overview}, the occupancy
encoder (\textbf{\S\ref{subsec:Encoder}}) extracts historical
features and initializes motion estimates.
A Motion-Attributed Relational Graph
(MARG, \textbf{\S\ref{subsec:IMRU}})
represents local motions and instance relations.
Iterative Motion--Relation Update (IMRU) jointly updates
these attributes to guide coherent geometry transport.
In parallel, Pose-Guided Static Propagation
(PGSP, \textbf{\S\ref{subsec:PGSP}}) produces future static
scene features using ego-poses.
The occupancy decoder (\textbf{\S\ref{subsec:Decoder}})
combines the transported dynamic representations with
static features to predict future occupancy.

\subsection{Occupancy Encoder}
\label{subsec:Encoder}
Using historical ego-poses $\mathcal{P}_{T-N_h+1:T}$,
we align historical occupancy grids
$\mathcal{O}_{T-N_h+1:T}$ to the current ego frame,
obtaining aligned occupancies $\bar{\mathcal{O}}$
and validity masks $\bar{\mathcal{V}}$.
A shared ResNet--FPN
encoder~\cite{CVPR2016_ResNet,CVPR2017_FPN}
encodes the embedded semantic labels and validity masks
into multi-scale BEV features
$\bar{\mathcal{F}}_{\mathrm{hist}}$.
The same encoder extracts features
$\mathcal{F}_{\mathrm{hist}}$ in the original per-frame
coordinates for historical reconstruction and to provide
detail features for decoding.

Historical BEV features provide temporal cues for
constructing context $\mathcal{C}$ and initializing
the velocity field $\mathbf{v}$.
Following GAST~\cite{ECCV2026_GAST}, a pose branch predicts
future ego-poses $\hat{\mathcal{P}}_{T+1:T+N_f}$ from
historical ego-motion and BEV features.
For subsequent propagation, $\mathcal{P}_{T+1:T+N_f}$
denotes the future poses used under the selected setting:
ground-truth poses when provided, and predicted poses
otherwise.

\subsection{Motion-Attributed Relational Graph}
\label{subsec:IMRU}
\noindent
\textbf{Graph Construction.}
We introduce a Motion-Attributed Relational Graph (MARG)
that jointly represents local motion and instance structure
for 4D occupancy forecasting:
\begin{equation}
\mathcal{G}
=
\bigl(\mathcal{V},\mathcal{E},h,d,\ell\bigr),
\label{eq:graph_definition}
\end{equation}
where $\mathcal{V}$ and $\mathcal{E}$ denote the node
and candidate edge sets, while $h$, $d$, and $\ell$
collect node features, motion attributes, and edge
relation logits, respectively.

The node and candidate edge sets are constructed from
the current-frame occupancy and validity mask:
\begin{equation}
(\mathcal{V},\mathcal{E})
=
\operatorname{InitGraph}
(\bar{\mathcal{O}}_T,\bar{\mathcal{V}}_T).
\label{eq:graph_construction}
\end{equation}
Each node represents a semantic pillar at a BEV grid
location, comprising valid occupied voxels of the same
movable semantic class.
The centroid of these voxels serves as the node's
reference position.
Candidate edges connect same-class pillars at fixed
BEV grid offsets across multiple spatial scales,
defining neighborhoods for relation estimation
and motion information exchange.

Node features $h$ provide contextual representations
for joint motion and relation estimation.
Motion attributes $d$ encode planar displacements
from source node positions to historical and future
time steps, expressed in the current ego reference frame.
Edge weights $w=\sigma(\ell)$ represent the strength
of same-instance relations, governing motion correction
and subsequent grouping for shared rigid transport.

\noindent
\textbf{Graph Initialization.}
We initialize node features, motion attributes,
and edge relation logits as
\begin{equation}
\begin{aligned}
h^0
&=f_{\mathrm{init}}
(\mathbf{f},\mathcal{C},\gamma,c,\mathbf{v}),\\
d^0
&=\bigl\{\Delta t_{\tau}\mathbf{v}\bigr\}_{\tau\in\mathcal{T}},\\
\ell^0
&=\ell^{\mathrm{prior}}
=\phi_{\mathrm{geo}}(\mathcal{E}),
\end{aligned}
\label{eq:graph_initialization}
\end{equation}
where $f_{\mathrm{init}}$ is a learnable projection
that combines sampled encoder features $\mathbf{f}$,
context $\mathcal{C}$, pillar geometry $\gamma$,
semantic labels $c$, and velocities $\mathbf{v}$
sampled at node locations.
The set $\mathcal{T}$ contains the historical and future
steps, and $\Delta t_{\tau}$ denotes the signed time
offset from the current frame.
The geometric prior $\phi_{\mathrm{geo}}$ assigns
logits that decrease with the BEV grid distance
between connected pillars.
Together, these attributes define the initialized graph
$\mathcal{G}^0=(\mathcal{V},\mathcal{E},h^0,d^0,\ell^0)$.

\noindent
\textbf{Iterative Graph Update.}
We introduce Iterative Motion--Relation Update (IMRU)
to jointly update the node motions and edge relations
of MARG.
As illustrated in Fig.~\ref{fig:overview}, IMRU performs
$R$ rounds of History-Guided Graph Update (HGGU).
Each round first incorporates historical evidence
into node features and candidate motions, then applies
Motion--Relation Coupling (MRC) to update edge relations
and correct node motions.
Starting from $\mathcal{G}^0$, we denote the graph
state at round $r$ by
$\mathcal{G}^r=(\mathcal{V},\mathcal{E},h^r,d^r,\ell^r)$,
with edge weights $w^r=\sigma(\ell^r)$.
The node and candidate edge sets remain fixed
throughout the updates.

Within each round, spatiotemporal interaction extracts
evidence from the aligned historical features
$\bar{\mathcal{F}}_{\mathrm{hist}}$ for the current
graph state.
This evidence is combined with graph neighborhood
information to form observations $e^r$.
RoundGRU~\cite{EMNLP2014_GRU} updates node features
across rounds, while MotionMLP predicts residual
motion updates at historical and future time offsets:
\begin{equation}
\begin{aligned}
\tilde{h}^r
&=\operatorname{RoundGRU}(e^r,h^r),\\
\tilde{d}^r
&=d^r+
\bigl\{
\operatorname{MotionMLP}(\tilde{h}^r,\Delta t_{\tau})
\bigr\}_{\tau\in\mathcal{T}}.
\end{aligned}
\label{eq:history_guided_update}
\end{equation}
The resulting node features and candidate motions
are then used by MRC in the following two updates.

\emph{Motion-to-relation update.}
Embed encodes discrepancies between candidate node
motions together with the fixed relative geometry
of candidate edges.
An MLP combines these embeddings with node features,
previous relation weights, and the normalized round
index $\rho_r=(r+1)/R$ to predict residual relation logits:
\begin{equation}
\begin{aligned}
\Delta\ell^r
&=
\operatorname{MLP}
\bigl(
\operatorname{Embed}(\tilde{d}^r),
\tilde{h}^r,w^r,\rho_r
\bigr),\\
\ell^{r+1}
&=\ell^{\mathrm{prior}}+\Delta\ell^r,\\
w^{r+1}
&=\sigma(\ell^{r+1}).
\end{aligned}
\label{eq:mac_relation}
\end{equation}
Each round predicts a new residual relative to the
fixed geometric prior, allowing relation estimates
to be revised as motion evidence changes.

\emph{Relation-to-motion update.}
The updated edge weights determine how strongly
neighboring pillars contribute to motion correction.
Weighted aggregation combines neighboring features
and candidate motions with each node's own attributes,
and a separate MLP predicts motion residuals:
\begin{equation}
\Delta d^r
=
\operatorname{MLP}
\bigl(
\operatorname{Aggregate}
(\tilde{h}^r,\tilde{d}^r,w^{r+1})
\bigr).
\label{eq:mac_motion}
\end{equation}
The residual-corrected motions undergo relation-weighted
local rigid fitting:
\begin{equation}
d^{r+1}
=
\operatorname{Fit}_{\mathrm{SE}(2)}
\bigl(
\tilde{d}^r+\Delta d^r,w^{r+1}
\bigr).
\label{eq:mac_rigid}
\end{equation}
At each time step, we fit a local rigid transformation
between source and predicted node positions within
each node's neighborhood.
Stronger relations assign greater weights to neighboring
nodes in the fitting, encouraging coherent motion
among related pillars.
Together with $h^{r+1}=\tilde{h}^r$, the updated motions
and relation logits form $\mathcal{G}^{r+1}$.
This procedure repeats for $r=0,\ldots,R-1$, with
corrected motions informing relation estimation
in subsequent rounds.

\noindent
\textbf{Rigid Group Fitting and Geometry Transport.}
After $R$ rounds, Rigid Group Fitting (RGF) converts
the inferred relations into connected node groups
by thresholding the edge weights.
Using the source node positions and predicted
displacements $d^R$, RGF fits a shared rigid
transformation to each group at each target time step
and applies it to the voxels comprising that group.
The transported geometry is subsequently transformed
into each target ego frame using the corresponding
future ego-pose.
We denote the resulting representation by
$\hat{\mathcal{G}}(\mathcal{V},\mathcal{E},h^R,d^R,\ell^R)$,
which provides the transported geometry and associated
features for future occupancy decoding.

\subsection{Pose-Guided Static Propagation}
\label{subsec:PGSP}
Static scene geometry remains stationary in the world frame,
while its ego-centric representation changes with vehicle
motion.
PGSP propagates historical static scene information into
future ego frames using ego-poses and historical context.
Aligned historical features $\bar{\mathcal{F}}_{\mathrm{hist}}$,
validity information $\bar{\mathcal{V}}$, and context
$\mathcal{C}$ are first fused through convolutional layers
and residual blocks.

As illustrated in Fig.~\ref{fig:overview}, the fused
features are spatially pooled and flattened to form
keys $K$ and values $V$.
In parallel, Sample retrieves features from the fused
historical representation using sampling locations
determined by future ego-poses
$\mathcal{P}_{T+1:T+N_f}$.
The sampled features are combined with spatial, pose,
and prediction-time embeddings to form queries $Q$.
Cross-attention~\cite{ICCV2021_crossvit} integrates
historical context into these queries, producing
future static scene features:
\begin{equation}
\mathcal{F}^{\mathrm{static}}_{T+1:T+N_f}
=
\operatorname{CrossAttn}(Q,K,V),
\label{eq:static_propagation}
\end{equation}
where $\operatorname{CrossAttn}$ includes residual
connections and a feed-forward network.

\subsection{Occupancy Decoder}
\label{subsec:Decoder}
The decoder combines future static features
$\mathcal{F}^{\mathrm{static}}_{T+1:T+N_f}$ from PGSP,
dynamic geometry and features transported using the
inferred MARG $\hat{\mathcal{G}}(h^R,d^R,\ell^R)$,
and current-frame detail features drawn from
$\mathcal{F}_{\mathrm{hist}}$.
These inputs are aligned in the target ego coordinate
frames and progressively fused to produce future
occupancy predictions $\hat{\mathcal{O}}_{T+1:T+N_f}$.

During training, the shared decoder also reconstructs
historical occupancy $\hat{\mathcal{O}}_{T-N_h+1:T}$
from the corresponding features in
$\mathcal{F}_{\mathrm{hist}}$, in each frame's
original ego coordinate system.
This reconstruction provides auxiliary supervision
for the encoder representations.

\subsection{Optimization and Training Details}
\label{subsec:Trainingdetails}
We train GraphWorld end-to-end using the occupancy
loss $\mathcal{L}_{\mathrm{occ}}$ and ego-pose loss
$\mathcal{L}_{\mathrm{pose}}$ adopted from
GAST~\cite{ECCV2026_GAST}, together with auxiliary
relation and motion losses.

We supervise edge relation logits at every graph update
round using balanced binary cross-entropy
$\mathcal{L}_{\mathrm{rel}}$, with same-instance labels
derived from ground-truth assignments and ambiguous
or unassigned endpoints excluded.
For motion supervision, Smooth L1 loss
$\mathcal{L}_{\mathrm{mot}}$ penalizes deviations between
predicted node positions and ground-truth trajectory
targets at valid historical and future steps, covering
intermediate predictions and final geometry transport.
Errors are first averaged within each object at each
time step to balance contributions across objects.

The overall objective is
\begin{equation}
\mathcal{L}
=
\mathcal{L}_{\mathrm{occ}}
+
\mathcal{L}_{\mathrm{pose}}
+
\lambda_{\mathrm{rel}}\mathcal{L}_{\mathrm{rel}}
+
\lambda_{\mathrm{mot}}\mathcal{L}_{\mathrm{mot}},
\label{eq:training_objective}
\end{equation}
where $\lambda_{\mathrm{rel}}=\lambda_{\mathrm{mot}}=0.5$.

\section{Instance Structure and Recovery Metrics}
\label{sec:ISR}
Voxel-level overlap alone does not fully characterize
structural quality: forecasts with similar IoU or mIoU
may differ in object completeness, fragmentation,
and inter-instance connections.
While prior work considers instance accuracy and structural
consistency~\cite{CVPR2024_pasco,arxiv2026_panobench,ICCV2025_uniocc},
jointly evaluating recovery and connectivity remains
important for semantic occupancy predictions without
predicted instance identities.
We introduce Instance Structure and Recovery (ISR),
comprising Connected Recovery (CR), which evaluates
instance recovery and within-instance connectivity,
and Separated Recovery (SR), which evaluates the
joint recovery and separation of neighboring instances.

Let $\mathcal{O}$ and $\hat{\mathcal{O}}$ denote GT and
predicted semantic labels on the voxel-center set $\Omega$.
For a GT instance $i$ of class $c_i$ with 3D box $B_i$,
we define its reference set and coverage as
\begin{equation}
\begin{aligned}
G_i
&=\{x\in\Omega\cap B_i\mid\mathcal{O}(x)=c_i\},\\
C_i
&=\frac{|G_i\cap\hat{\mathcal{O}}_{c_i}|}{|G_i|},
\end{aligned}
\label{eq:instance_coverage}
\end{equation}
where
$\hat{\mathcal{O}}_{c_i}
=\{x\in\Omega\mid\hat{\mathcal{O}}(x)=c_i\}$.
We evaluate eight movable-object classes.
We exclude boundary-truncated boxes and voxels contained
in multiple same-class instance boxes, retaining reference
sets with at least 10 voxels.

\noindent
\textbf{Connected Recovery (CR).}
CR measures how much of an instance is recovered while
accounting for fragmentation.
We first partition $G_i$ into its 26-connected components
$G_{i\ell}$, so natural GT disconnections are not penalized.
Let $h_{i\ell k}$ denote the sizes of the 26-connected
components of $G_{i\ell}\cap\hat{\mathcal{O}}_{c_i}$,
and let $s_{i\ell}=\sum_k h_{i\ell k}$.
We define
\begin{equation}
\mathrm{CR}_i
=(1-\lambda)C_i+
\frac{\lambda}{|G_i|}
\sum_{\ell:s_{i\ell}>0}
\frac{\sum_k h_{i\ell k}^{2}}{s_{i\ell}}, \ \lambda=0.5
\label{eq:connected_recovery}
\end{equation}
For a fixed number of recovered voxels within each GT
component, fragmentation reduces the score.

\begin{table*}[t]
    \centering
    \caption{
    4D occupancy forecasting performance on the Occ3D-nuScenes~\cite{NIPS23_Occ3D}. Input denotes the modality of input apart from the ego trajectory. 
    \textbf{Bold} and \underline{underlined} values indicate the best and second-best results within each setting, respectively.
    }
    \label{tab:occ3d_forecasting}
    \tiny
    \setlength{\tabcolsep}{5pt}
    \renewcommand{\arraystretch}{1}
    \setlength{\aboverulesep}{0.2ex}
    \setlength{\belowrulesep}{0.3ex}
    \resizebox{\textwidth}{!}{%
    \begin{tabular}{lccc|cccc|cccc}
       \toprule
        \multirow{2}{*}{Method}
        & \multirow{2}{*}{Venue}
        & \multirow{2}{*}{Input}
        & \multirow{2}{*}{Ego traj.}
        & \multicolumn{4}{c|}{Semantic mIoU (\%) $\uparrow$}
        & \multicolumn{4}{c}{Geometric IoU (\%) $\uparrow$}
        \\[-3pt]
        & & & &
        1s & 2s & 3s & Avg. &
        1s & 2s & 3s & Avg. \\
        \midrule

        OccWorld-D~\cite{ECCV2024_occworld}
        & ECCV'24 & Camera & Pred.
        & 11.55 & 8.10 & 6.22 & 8.62
        & 18.90 & 16.26 & 14.43 & 16.53 \\

        DFIT-OccWorld~\cite{ArXiv2024_DFITOccworld}
        & arXiv'24 & Camera & Pred.
        & 13.38 & 10.16 & 7.96 & 10.50
        & 19.18 & 16.85 & 15.02 & 17.02 \\

        RenderWorld~\cite{ICRA2025_Renderworld}
        & ICRA'25 & Camera & Pred.
        & 2.83 & 2.55 & 2.37 & 2.58
        & 14.61 & 13.61 & 12.98 & 13.73 \\

        PreWorld~\cite{ICLR2025_Preworld}
        & ICLR'25 & Camera & Pred.
        & 12.27 & 9.24 & 7.15 & 9.55
        & 23.62 & 21.62 & 19.63 & 21.62 \\

        GAST-A~\cite{ECCV2026_GAST}
        & ECCV'26 & Camera & Pred.
        & \underline{19.68} & \underline{14.25}
        & \underline{10.97} & \underline{14.97}
        & \underline{27.85} & \underline{23.16}
        & \underline{20.09} & \underline{23.70} \\

        \rowcolor{ourslavender}
        GraphWorld-A
        & -- & Camera & Pred.
        & \textbf{19.86} & \textbf{14.54}
        & \textbf{11.01} & \textbf{15.14}
        & \textbf{28.14} & \textbf{23.77}
        & \textbf{20.59} & \textbf{24.17} \\
        \midrule

        DOME-S~\cite{ArXiv2024_DOME}
        & arXiv'24 & Camera & GT
        & 17.79 & 14.23 & 11.58 & 14.53
        & 26.39 & 23.20 & 20.42 & 23.33 \\

        $I^2$-World-S~\cite{ICCV2025_I2World}
        & ICCV'25 & Camera & GT
        & 21.67 & 18.78 & 16.47 & 18.97
        & 30.55 & 28.76 & 26.99 & 28.77 \\

        GAST-A~\cite{ECCV2026_GAST}
        & ECCV'26 & Camera & GT
        & \underline{23.50} & \underline{20.52}
        & \underline{17.61} & \underline{20.54}
        & \underline{31.44} & \underline{29.57}
        & \underline{27.55} & \underline{29.52} \\

        \rowcolor{ourslavender}
        GraphWorld-A
        & -- & Camera & GT
        & \textbf{23.82} & \textbf{21.32}
        & \textbf{18.96} & \textbf{21.37}
        & \textbf{31.62} & \textbf{29.91}
        & \textbf{28.18} & \textbf{29.90} \\
        \midrule

        Copy\&Paste~\cite{ECCV2024_occworld}
        & ECCV'24 & 3D-Occ & Pred.
        & 14.91 & 10.54 & 8.52 & 11.33
        & 24.47 & 19.77 & 17.31 & 20.52 \\

        OccWorld~\cite{ECCV2024_occworld}
        & ECCV'24 & 3D-Occ & Pred.
        & 25.78 & 15.14 & 10.51 & 17.14
        & 34.63 & 25.07 & 20.18 & 26.63 \\

        RenderWorld~\cite{ICRA2025_Renderworld}
        & ICRA'25 & 3D-Occ & Pred.
        & 28.69 & 18.89 & 14.83 & 20.80
        & 37.74 & 28.41 & 24.08 & 30.08 \\

        COME~\cite{NeurIPS2026_COME}
        & NeurIPS'26 & 3D-Occ & Pred.
        & 30.57 & 19.91 & 13.38 & 21.29
        & 36.96 & 28.26 & 21.86 & 29.03 \\

        DFIT-OccWorld~\cite{ArXiv2024_DFITOccworld}
        & arXiv'24 & 3D-Occ & Pred.
        & 31.68 & 21.29 & 15.18 & 22.71
        & 40.28 & 31.24 & 25.29 & 32.27 \\

        GAST~\cite{ECCV2026_GAST}
        & ECCV'26 & 3D-Occ & Pred.
        & \underline{38.60} & \underline{24.79}
        & \textbf{18.54} & \underline{27.38}
        & \underline{44.69} & \underline{34.21}
        & \underline{28.85} & \underline{35.90} \\

        \rowcolor{ourslavender}
        GraphWorld
        & -- & 3D-Occ & Pred.
        & \textbf{40.46} & \textbf{25.33}
        & \underline{18.05} & \textbf{27.95}
        & \textbf{46.94} & \textbf{35.22}
        & \textbf{29.05} & \textbf{37.07} \\
        \midrule

        DOME~\cite{ArXiv2024_DOME}
        & arXiv'24 & 3D-Occ & GT
        & 35.11 & 25.89 & 20.29 & 27.10
        & 43.99 & 35.36 & 29.74 & 36.36 \\

        UniScene~\cite{CVPR2025_Uniscene}
        & CVPR'25 & 3D-Occ & GT
        & 35.37 & 29.59 & 25.08 & 31.76
        & 38.34 & 32.70 & 29.09 & 34.84 \\

        $I^2$-World~\cite{ICCV2025_I2World}
        & ICCV'25 & 3D-Occ & GT
        & 47.62 & 38.58 & 32.98 & 39.73
        & 54.29 & 49.43 & 45.69 & 49.80 \\

        COME~\cite{NeurIPS2026_COME}
        & NeurIPS'26 & 3D-Occ & GT
        & 42.75 & 32.97 & 26.98 & 34.23
        & 50.57 & 43.47 & 38.36 & 44.13 \\

        GenieDrive~\cite{CVPR2026_GenieDrive}
        & CVPR'26 & 3D-Occ & GT
        & 50.47 & 41.49 & 35.84 & 42.60
        & 56.88 & 51.48 & 47.10 & 51.82 \\

        GAST~\cite{ECCV2026_GAST}
        & ECCV'26 & 3D-Occ & GT
        & \underline{55.54} & \underline{46.33}
        & \underline{40.18} & \underline{47.40}
        & \underline{60.77} & \underline{55.97}
        & \underline{51.96} & \underline{56.24} \\

        \rowcolor{ourslavender}
        GraphWorld
        & -- & 3D-Occ & GT
        & \textbf{62.15} & \textbf{51.62}
        & \textbf{44.96} & \textbf{52.91}
        & \textbf{69.34} & \textbf{64.05}
        & \textbf{60.21} & \textbf{64.53} \\

        \bottomrule
    \end{tabular}
    }
       \vskip -0.1in
\end{table*}

\begin{table}[t]
    \centering
    \caption{Comparison on Occ3D-nuScenes with GT occupancy and
    GT ego trajectories.}
    \label{tab:isr_comparison_temporal}
    \scriptsize
    \setlength{\tabcolsep}{1.5pt}
    \renewcommand{\arraystretch}{1.08}
    \setlength{\aboverulesep}{0.2ex}
    \setlength{\belowrulesep}{0.3ex}

    \resizebox{\columnwidth}{!}{%
    \begin{tabular}{l|cccc|cccc|c}
        \toprule
        \multirow{2}{*}{Method}
        & \multicolumn{4}{c|}{CR (\%) $\uparrow$}
        & \multicolumn{4}{c|}{SR (\%) $\uparrow$}
        & \multicolumn{1}{c}{DmIoU} \\[-1pt]
        & 1s & 2s & 3s & Avg.
        & 1s & 2s & 3s & Avg.
        & \multicolumn{1}{c}{Avg. $\uparrow$} \\
        \midrule

        $I^2$-World~\cite{ICCV2025_I2World}
        & 66.15 & 49.66 & 39.14 & 51.65
        & 42.47 & 28.62 & 21.35 & 30.81
        & 35.45 \\

        COME~\cite{NeurIPS2026_COME}
        & 40.10 & 25.12 & 18.92 & 28.05
        & 29.24 & 17.49 & 12.52 & 19.75
        & 18.77 \\

        Genie~\cite{CVPR2026_GenieDrive}
        & 72.01 & 56.70 & 46.65 & 58.45
        & 44.50 & 29.21 & 20.43 & 31.38
        & 37.33 \\

        GAST~\cite{ECCV2026_GAST}
        & \underline{74.30} & \underline{58.81}
        & \underline{47.48} & \underline{60.20}
        & \underline{48.94} & \underline{37.63}
        & \underline{29.61} & \underline{38.72}
        & \underline{40.02} \\

        \rowcolor{ourslavender}
        GraphWorld
        & \textbf{81.01} & \textbf{63.36}
        & \textbf{50.47} & \textbf{64.94}
        & \textbf{65.57} & \textbf{48.74}
        & \textbf{38.24} & \textbf{50.85}
        & \textbf{45.42} \\

        \bottomrule
    \end{tabular}%
    }
     \vskip -0.1in
\end{table}

\noindent
\textbf{Separated Recovery (SR).}
SR measures whether neighboring instances are both recovered
and remain separate.
We consider same-class GT pairs $(i,j)$ whose minimum
inter-support distance is at most $2\,\mathrm{m}$.
Each reference support must be 26-connected, and the
full-grid same-class GT component containing it must
not intersect the reference support of any other
annotated instance.
Let $K_{c_i k}$ be the 26-connected components of the full
predicted class occupancy $\hat{\mathcal{O}}_{c_i}$, and
$p_{ik}=|G_i\cap K_{c_i k}|/|G_i|$.
We define
\begin{equation}
\mathrm{SR}_{ij}
=C_iC_j-\sum_k p_{ik}p_{jk}.
\label{eq:separated_recovery}
\end{equation}
This is the probability that two voxels sampled independently
and uniformly from the respective supports are correctly
recovered in distinct predicted components.
Full-grid connectivity captures connections outside instance
boxes, while the recovery term prevents missing predictions
from receiving separation credit.
Further evaluation details and metric properties are provided
in the Sec.~\ref{supp:ISR} of Supp.  Mat..

\section{Experiments}
\subsection{Experimental Setup}
We conduct experiments on Occ3D-nuScenes~\cite{NIPS23_Occ3D}
and evaluate cross-dataset generalization on Occ3D-Waymo~\cite{CVPR2020_Waymo}
without fine-tuning.
In the standard setting, GraphWorld takes four historical
occupancy frames sampled at 2 Hz and forecasts six future
frames over a 3s horizon.
We report IoU and mIoU for geometric and semantic occupancy
accuracy, DmIoU for the eight movable-object classes,
and the proposed CR and SR metrics for instance structure
evaluation.
Results are evaluated at 1s, 2s, and 3s, with Avg.\ denoting
their mean.
GraphWorld is trained for 30 epochs using
AdamW~\cite{arXiv2017_AdamW}.
Additional dataset, implementation, and training details
are provided in the Sec.~\ref{supp:ExpSetup} of Supp. Mat..

\begin{table}[t]
    \centering
    \caption{
    Long-horizon occupancy forecasting from 1s to 8s.
    }
    \label{tab:long_horizon}

    \scriptsize
    \setlength{\tabcolsep}{1.5pt}
    \renewcommand{\arraystretch}{1.08}
    \setlength{\aboverulesep}{0.2ex}
    \setlength{\belowrulesep}{0.3ex}

    \resizebox{\columnwidth}{!}{%
    \begin{tabular}{l|cccccccc|c}
        \toprule
        \multirow{2}{*}{Method}
        & \multicolumn{9}{c}{Semantic mIoU (\%) $\uparrow$}
        \\[-1pt]
        & 1s & 2s & 3s & 4s & 5s & 6s & 7s & 8s & Avg. \\
        \midrule

        DOME~\cite{ArXiv2024_DOME}
        & 30.10 & 21.35 & 17.36 & 14.86
        & 12.61 & 11.03 & 10.00 & 9.34 & 15.83 \\

        COME~\cite{NeurIPS2026_COME}
        & 33.78 & 24.57 & 21.35 & 18.25
        & 15.84 & 13.85 & 12.99 & 11.96 & 19.07 \\

        GAST~\cite{ECCV2026_GAST}
        & \underline{36.23} & \underline{30.61}
        & \underline{27.13} & \underline{24.36}
        & \underline{21.98} & \underline{19.81}
        & \underline{17.83} & \underline{15.96}
        & \underline{24.12} \\

        \rowcolor{ourslavender}
        GraphWorld
        & \textbf{59.13} & \textbf{49.63}
        & \textbf{43.34} & \textbf{37.42}
        & \textbf{33.76} & \textbf{30.61}
        & \textbf{27.17} & \textbf{24.72}
        & \textbf{38.22} \\

        \midrule
        \multirow{2}{*}{Method}
        & \multicolumn{9}{c}{Geometric IoU (\%) $\uparrow$}
        \\[-1pt]
        & 1s & 2s & 3s & 4s & 5s & 6s & 7s & 8s & Avg. \\
        \midrule

        DOME~\cite{ArXiv2024_DOME}
        & 39.04 & 31.20 & 27.14 & 24.73
        & 22.32 & 20.28 & 19.05 & 17.97 & 25.21 \\

        COME~\cite{NeurIPS2026_COME}
        & 44.20 & 36.25 & 32.86 & 30.03
        & 26.93 & 24.70 & 23.30 & 21.44 & 29.96 \\

        GAST~\cite{ECCV2026_GAST}
        & \underline{49.09} & \underline{45.11}
        & \underline{42.11} & \underline{39.52}
        & \underline{37.19} & \underline{34.99}
        & \underline{32.87} & \underline{30.87}
        & \underline{39.06} \\

        \rowcolor{ourslavender}
        GraphWorld
        & \textbf{67.68} & \textbf{62.64}
        & \textbf{58.60} & \textbf{51.84}
        & \textbf{48.35} & \textbf{45.13}
        & \textbf{40.44} & \textbf{37.56}
        & \textbf{51.53} \\

        \bottomrule
    \end{tabular}%
    }
   \vskip -0.1in
\end{table}

\subsection{Quantitative Comparison}

\begin{figure*}[t]
    \centering
    \includegraphics[width=0.97\textwidth]{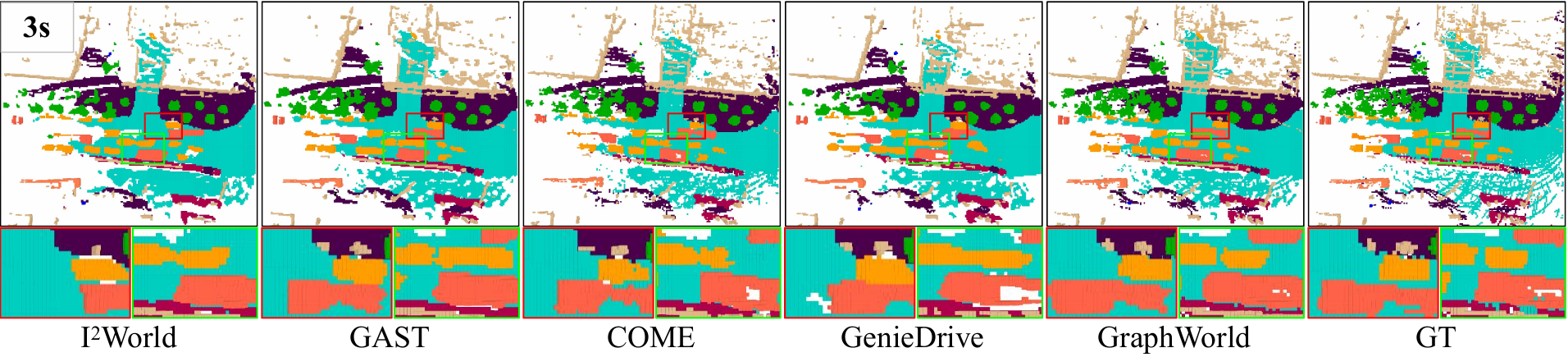}
    \caption{Qualitative results of GraphWorld on Occ3D-nuScenes.}
    \label{fig:SampleVision}
\end{figure*}

\begin{figure}[t]
    \centering
    \includegraphics[width=0.48\textwidth]{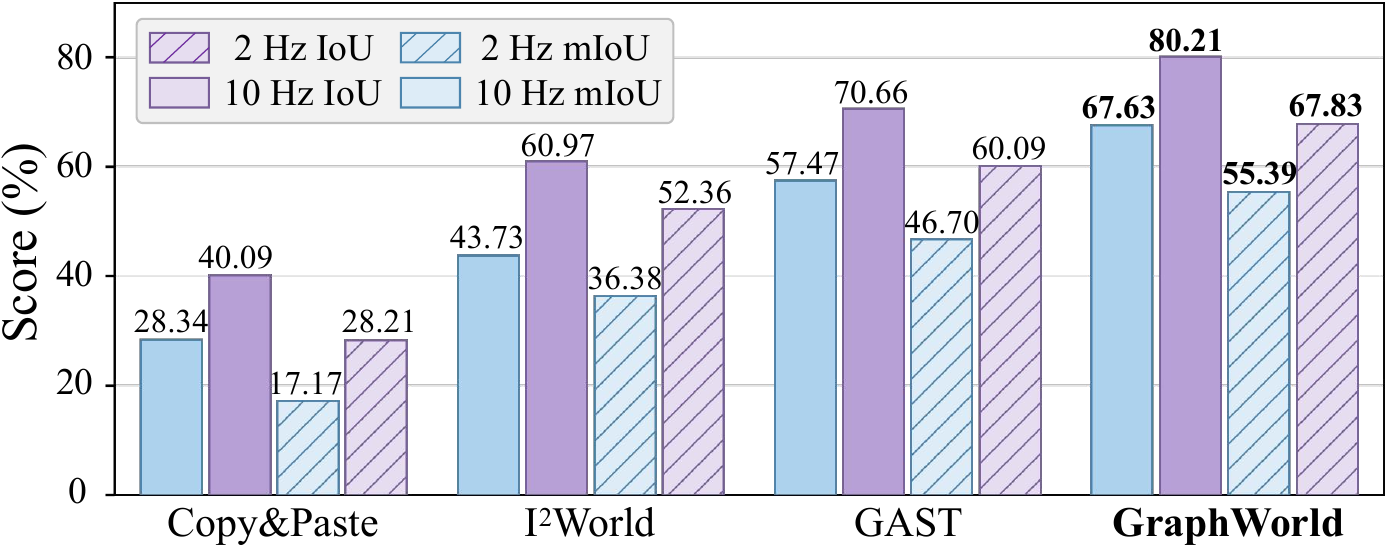}
    \caption{\textbf{Zero-shot forecasting on Occ3D-Waymo.}}
    \vskip -0.1in
    \label{fig:waymo_generalization}
\end{figure}

\noindent
\textbf{4D occupancy forecasting.}
Table~\ref{tab:occ3d_forecasting} compares methods on
Occ3D-nuScenes under four combinations of camera or GT
occupancy inputs and predicted or GT ego trajectories.
GraphWorld-A and GAST-A share the ALOcc~\cite{ICCV2025_ALOcc}
frontend, while -S denotes STCOcc~\cite{CVPR2025_STCOcc} inputs.

With ALOcc inputs and predicted ego trajectories,
GraphWorld-A achieves 15.14\% average mIoU and 24.17\%
average IoU, respectively.
With GT trajectories, these scores increase to 21.37\%
and 29.90\%, with the mIoU gain over GAST-A growing
from 0.32 points at 1s to 1.35 at 3s.

With GT occupancy and predicted ego trajectories,
GraphWorld achieves 27.95\% average mIoU and 37.07\%
average IoU, improving over GAST by 0.57 and 1.17 points.
With both GT occupancy and GT trajectories, GraphWorld
achieves its largest average gains of 5.51 and 8.29 points.
These improvements hold across all three forecasting
horizons, demonstrating gains in both semantic and
geometric forecasting accuracy.

\noindent
\textbf{Instance Structure and Recovery.}
Table~\ref{tab:isr_comparison_temporal} compares
instance-level forecasting quality.
GraphWorld achieves the highest CR and SR across all
three forecasting intervals, averaging 64.94\% and
50.85\%, respectively.
These exceed GAST by 4.74 and 12.13 points, indicating
improved recovery and connectivity within instances,
with a larger gain in joint recovery and separation
between instances.
GraphWorld also achieves 45.42\% average DmIoU,
compared with GAST's 40.02\%, demonstrating improved
semantic occupancy accuracy over movable-object classes.

\noindent
\textbf{Long-term forecasting.}
With GT occupancy inputs and GT ego trajectories,
we extend the forecasting horizon to 8s.
GraphWorld achieves the highest mIoU and IoU at every
horizon from 1s to 8s (Table~\ref{tab:long_horizon}),
averaging 38.22\% and 51.53\%, respectively,
and exceeding GAST by 14.10 and 12.47 points.
At 8s, GraphWorld achieves 24.72\% mIoU and 37.56\% IoU,
compared with GAST's 15.96\% and 30.87\%,
showing sustained gains over longer horizons.

\noindent
\textbf{Zero-shot forecasting.}
We evaluate GraphWorld on Occ3D-Waymo without fine-tuning.
GraphWorld outperforms all compared methods at both
sampling rates (Fig.~\ref{fig:waymo_generalization}).
At 10 Hz, it achieves 67.63\% mIoU and 80.21\% IoU,
exceeding GAST by 10.16 and 9.55 points, respectively.
At 2 Hz, it reaches 55.39\% mIoU and 67.83\% IoU,
with corresponding gains of 8.69 and 7.74 points.

\subsection{Qualitative Evaluation}
Fig.~\ref{fig:SampleVision} presents qualitative comparisons
on Occ3D-nuScenes at forecasting horizons of 1s, 2s, and 3s.
While the compared methods capture the overall scene layout,
their predictions differ in the structure and placement
of dynamic objects.
In the highlighted regions, GraphWorld preserves more
complete object shapes and clearer separation between
neighboring instances, with predicted positions more closely
aligned with the ground truth.
More samples are provided in the Sec.~\ref{supp:QualEva} of Supp. Mat..

\subsection{Efficiency Analysis}
We evaluate computational efficiency using an NVIDIA GeForce RTX 5090 GPU.
As shown in Table~\ref{tab:efficiency_comparison}, GraphWorld requires
7.17M parameters and 0.14T FLOPs, the lowest among
the compared methods.
Compared with GAST, it reduces the parameter count by
40.67\% and FLOPs by 84.94\%, while maintaining a comparable
running time of 64.11\,ms versus 61.35\,ms.

\begin{table}[t]
    \centering
    \scriptsize
    \caption{Comparison of computational cost and inference time.}
    \label{tab:efficiency_comparison}
    \setlength{\tabcolsep}{3pt}
    \renewcommand{\arraystretch}{1.15}
    \begin{tabular}{lccccc}
        \toprule
        Metric & DOME & COME & $I^{2}$-World & GAST & GraphWorld \\
        \midrule
        Params (M) $\downarrow$
        & 444.07 & 692.97 & 22.68 & 12.09 & \textbf{7.17} \\
        FLOPs (T) $\downarrow$
        & 57.85 & 92.79 & 1.01 & 0.91 & \textbf{0.14} \\
        Running time (ms) $\downarrow$
        & 969.39 & 2,718.42 & 139.46 & \textbf{61.35} & 64.11 \\
        \bottomrule
    \end{tabular}
\end{table}

\subsection{Ablation Studies}
\label{sec:ablation}
\noindent
\textbf{Effect of model design choices.}
We evaluate progressively enriched prediction configurations
in Table~\ref{tab:component_ablation}.
The Single-Frame Prediction (SFP) baseline predicts future
occupancy from current-frame features, achieving
34.25\% mIoU and 45.66\% IoU.
Ego-Aligned Prediction (EAP) introduces ego-motion
alignment, increasing these scores to 46.92\% and
60.56\%, respectively.
Independent Motion Propagation (IMP) further incorporates
local motion modeling, improving mIoU to 49.58\%
and DmIoU to 42.18\%.
CR and SR increase by 7.73 and 4.60 points,
respectively, despite a slight decrease in IoU.
Adding Semantic Evidence Fusion (SEF) to integrate
semantic evidence into prediction raises mIoU and IoU
to 51.88\% and 64.17\%.
Further incorporating Pose-Guided Static Propagation
(PGSP) yields 52.18\% mIoU and 64.30\% IoU.

Using this configuration as the reference, we examine
Motion-to-Relation (M2R) and Relaion-to-Motion (R2M)
separately.
Enabling M2R improves CR from 64.44\% to 66.84\%
and SR from 46.40\% to 50.49\%, supporting the use
of motion cues to infer instance relations.
Enabling R2M increases mIoU from 52.18\% to 52.82\%
and DmIoU from 44.07\% to 45.06\%, together with
improvements in CR and SR.
This indicates that inferred relations provide
useful constraints for motion estimation.

Combining both directions achieves the highest mIoU,
IoU, SR, and DmIoU among the evaluated configurations,
reaching 52.91\%, 64.53\%, 50.85\%, and 45.43\%,
respectively.
Compared with the configuration without either direction,
the full model improves SR by 4.45 points
and DmIoU by 1.36 points.
Although its CR is lower than that of either
single-direction variant, it remains above the reference
configuration.

\begin{table}[t]
    \centering
    \caption{Progressive component ablation and analysis of
    reciprocal refinement in GraphWorld.}
    \label{tab:component_ablation}
    \scriptsize
    \setlength{\tabcolsep}{2pt}
    \renewcommand{\arraystretch}{1.12}
    \setlength{\aboverulesep}{0.2ex}
    \setlength{\belowrulesep}{0.3ex}

    \resizebox{\columnwidth}{!}{%
    \begin{tabular}{cccccc|ccccc}
        \toprule
        \multicolumn{6}{c|}{Components}
        & \multicolumn{5}{c}{Metrics (\%) $\uparrow$} \\[-2pt]
        EAP & IMP & SEF & PGSP & M2R & R2M
        & mIoU & IoU & CR & SR & DmIoU \\
        \midrule

        & & & & &
        & 34.25 & 45.66 & 40.85 & 13.14 & 25.31 \\

        $\checkmark$ & & & & &
        & 46.92 & 60.56 & 54.81 & 40.86 & 35.79 \\

        $\checkmark$ & $\checkmark$ & & & &
        & 49.58 & 60.31 & 62.54 & 45.46 & 42.18 \\

        $\checkmark$ & $\checkmark$ & $\checkmark$ & & &
        & 51.88 & 64.17 & 64.07 & 46.96 & 43.55 \\

        $\checkmark$ & $\checkmark$ & $\checkmark$
        & $\checkmark$ & &
        & 52.18 & 64.30 & 64.44 & 46.40 & 44.07 \\

        \midrule
        $\checkmark$ & $\checkmark$ & $\checkmark$
        & $\checkmark$ & $\checkmark$ &
        & 52.68
        & 64.20
        & \textbf{66.84}
        & \underline{50.49}
        & \underline{45.29} \\

        $\checkmark$ & $\checkmark$ & $\checkmark$
        & $\checkmark$ & & $\checkmark$
        & \underline{52.82}
        & \underline{64.40}
        & \underline{66.10}
        & 49.29
        & 45.06 \\

        \rowcolor{ourslavender}
        $\checkmark$ & $\checkmark$ & $\checkmark$
        & $\checkmark$ & $\checkmark$ & $\checkmark$
        & \textbf{52.91}
        & \textbf{64.53}
        & 64.94
        & \textbf{50.85}
        & \textbf{45.43} \\

        \bottomrule
    \end{tabular}%
    }
\end{table}

\begin{figure}[t]
    \centering
    \includegraphics[width=0.48\textwidth]{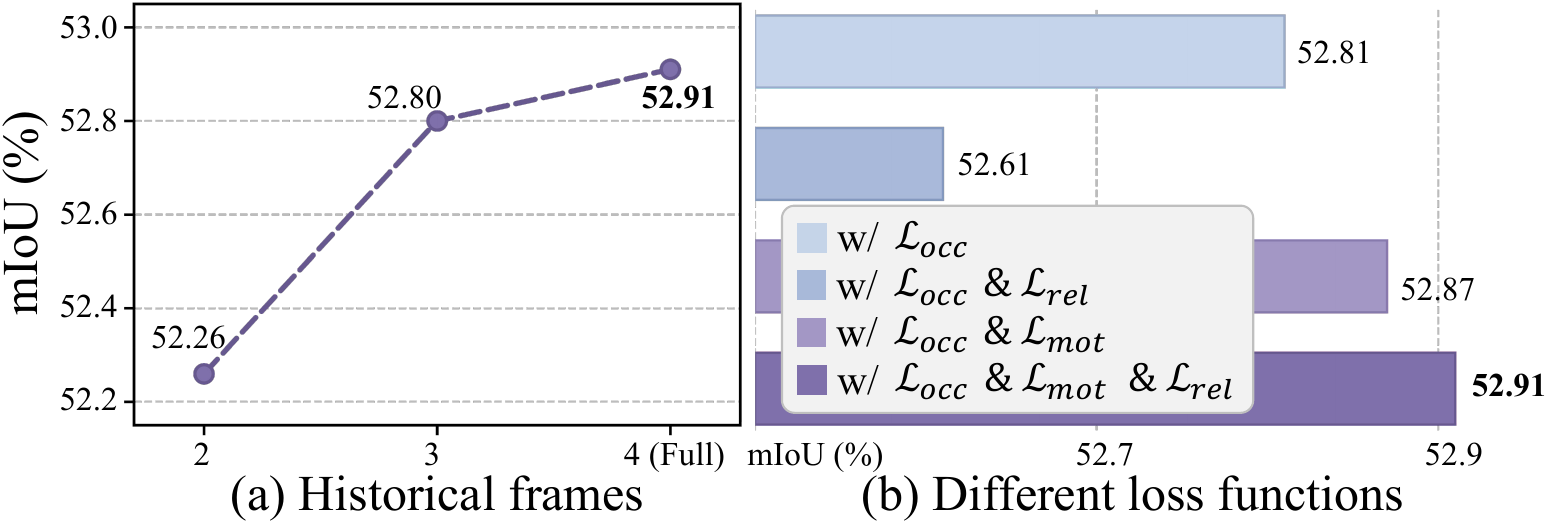}
    \caption{
Ablation study of GraphWorld with (a) different num
bers of historical frames and (b) different loss functions.
}
\label{fig:history_loss_ablation}
    \label{fig:Param}
\end{figure}

\noindent
\textbf{Effect of the number of historical frames.}
We examine the effect of historical context by varying
the number of input frames from two to four.
As shown in the left panel of
Fig.~\ref{fig:history_loss_ablation},
the average mIoU increases from 52.26\% with two frames
to 52.80\% with three frames and 52.91\% with four frames.
The improvement is larger when increasing the input
from two to three frames, while the fourth frame
provides a smaller additional gain.
These results indicate that historical observations
benefit future occupancy prediction, with diminishing
gains over the evaluated range.
We use four historical frames in the full model.

\begin{figure}[t]
    \centering
    \includegraphics[width=0.47\textwidth]{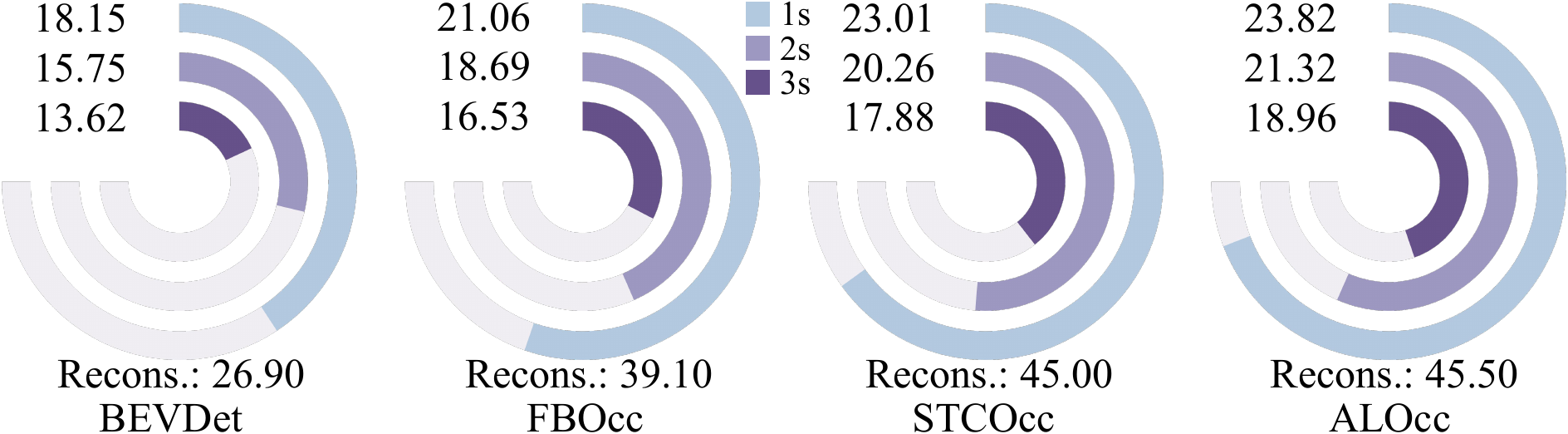}
    \caption{Effect of occupancy input quality on GraphWorld.}
   \vskip -0.1in
    \label{fig:input_quality}
\end{figure}

\noindent
\textbf{Effect of the loss functions.}
We investigate the contributions of the auxiliary relation
and motion losses through different supervision combinations.
As shown in the right panel of
Fig.~\ref{fig:history_loss_ablation},
the model without either auxiliary loss achieves
52.81\% mIoU.
Adding the motion loss alone improves mIoU to 52.87\%,
whereas adding the relation loss alone yields 52.61\%.
Jointly applying both losses achieves the highest
mIoU of 52.91\%.
These results show that relation supervision alone
does not improve mIoU in this experiment, but provides
an additional gain when combined with motion supervision.
We therefore retain both auxiliary losses in the full model.
More ablations are provided in  the Sec.~\ref{supp:Abla} of Supp. Mat..

\subsection{Effect of occupancy input quality.}
We evaluate GraphWorld with occupancy inputs from
BEVDet~\cite{arXiv2022_bevdet4d}, FBOcc~\cite{arXiv2023_fbocc}, STCOcc~\cite{CVPR2025_STCOcc}, and ALOcc~\cite{ICCV2025_ALOcc}.
As shown in Fig.~\ref{fig:input_quality},
higher reconstruction mIoU consistently corresponds
to better forecasting performance at all three horizons.
Replacing BEVDet with ALOcc increases reconstruction
mIoU from 26.90\% to 45.50\% and 3s forecasting
mIoU from 13.62\% to 18.96\%, indicating that
GraphWorld benefits from more accurate occupancy inputs.

\section{Conclusion}
In this work, we presented GraphWorld, a 4D occupancy
forecasting framework that jointly modeled local motions
and instance relations through a Motion-Attributed
Relational Graph.
Guided by historical observations, iterative graph inference
coupled motion estimation with relation updates
to support coherent geometry transport and reduce
structural inconsistencies and positional drift.
We also introduced Instance Structure and Recovery (ISR)
to evaluate instance recovery, within-instance connectivity,
and inter-instance separation beyond voxel-level overlap.
Experiments on Occ3D-nuScenes demonstrated improvements
in forecasting accuracy and instance structure recovery,
while efficiency analysis showed lower parameter counts
and computational costs than the compared methods.

\section{LLM Usage Statement}
OpenAI's ChatGPT was used for language editing 
and grammatical refinement throughout the manuscript. 
All AI-assisted text was reviewed and verified by the 
authors,who take full responsibility for the final content.

{
    \small
    \bibliographystyle{ieeenat_fullname}
    \bibliography{main}

@String(CVPR= {IEEE Conf. Comput. Vis. Pattern Recog.})

@String(ICCV= {Int. Conf. Comput. Vis.})

@String(ECCV= {Eur. Conf. Comput. Vis.})

@String(ICLR = {Int. Conf. Learn. Represent.})

@String(AAAI = {AAAI})

@String(CVPR  = {CVPR})

@String(ICCV  = {ICCV})

@String(ECCV  = {ECCV})

@String(ICLR  = {ICLR})

@inproceedings{ECCV2024_occworld,
  title={Occworld: Learning a 3d occupancy world model for autonomous driving},
  author={Zheng, Wenzhao and Chen, Weiliang and Huang, Yuanhui and Zhang, Borui and Duan, Yueqi and Lu, Jiwen},
  booktitle={ECCV},
  pages={55--72},
  year={2024},
}

@inproceedings{CVPR2025_dio,
  title={Dio: Decomposable implicit 4d occupancy-flow world model},
  author={Diehl, Christopher and Sykora, Quinlan and Agro, Ben and Gilles, Thomas and Casas, Sergio and Urtasun, Raquel},
  booktitle={CVPR},
  pages={27456--27466},
  year={2025}
}

@inproceedings{CVPR2024_pasco,
  title={Pasco: Urban 3d panoptic scene completion with uncertainty awareness},
  author={Cao, Anh-Quan and Dai, Angela and De Charette, Raoul},
  booktitle={CVPR},
  pages={14554--14564},
  year={2024}
}

@article{arxiv2026_panobench,
  title={PanoBench: A Panoptic Occupancy Prediction Benchmark for Autonomous Driving},
  author={Feng, Yi and Guo, Zizhan and Ma, Yu and Zhang, Mengtan and Wu, Jin and Ye, Wei and Wang, Hanli and Chen, Qijun and Wang, Danwei and Fan, Rui and others},
  journal={arXiv preprint arXiv:2610.23537},
  year={2026}
}

@inproceedings{AAAI2025_Occworld,
  title={Driving in the occupancy world: Vision-centric 4d occupancy forecasting and planning via world models for autonomous driving},
  author={Yang, Yu and Mei, Jianbiao and Ma, Yukai and Du, Siliang and Chen, Wenqing and Qian, Yijie and Feng, Yuxiang and Liu, Yong},
  booktitle={AAAI},
  pages={9327--9335},
  year={2025}
}

@inproceedings{ICCV2025_I2World,
  title={{I2-World}: Intra-Inter Tokenization for Efficient Dynamic 4D Scene Forecasting},
  author={Liao, Zhimin and Wei, Ping and Zhang, Ruijie and Chen, Shuaijia and Wang, Haoxuan and Ren, Ziyang},
  booktitle={ICCV},
  pages={25810--25819},
  year={2025},
}

@article{NeurIPS2026_COME,
  title={Come: Adding scene-centric forecasting control to occupancy world model},
  author={Shi, Yining and Jiang, Kun and Meng, Qiang and Wang, Ke and Wang, Jiabao and Sun, Wenchao and Wen, Tuopu and others},
  journal={NeurIPS},
  pages={70--96},
  year={2026}
}

@inproceedings{ECCV2026_GAST,
  title={Geometry-Aware Spatio-Temporal Context Modeling for 4D Occupancy Forecasting},
  author={Chen, Sitao and Zhuang, Zhuangwei and Luo, Hui and Wu, Qingyao and Tan, Mingkui},
  booktitle={ECCV},
  pages={382--399},
  year={2026}
}

@inproceedings{CVPR2026_GenieDrive,
  title={Geniedrive: Towards physics-aware driving world model with 4d occupancy guided video generation},
  author={Yang, Zhenya and Liu, Zhe and Lu, Yuxiang and Hou, Liping and Miao, Chenxuan and Peng, Siyi and Feng, Bailan and Bai, Xiang and Zhao, Hengshuang},
  booktitle={CVPR},
  pages={35680--35690},
  year={2026}
}

@article{ArXiv2024_DFITOccworld,
  title={An efficient occupancy world model via decoupled dynamic flow and image-assisted training},
  author={Zhang, Haiming and Xue, Ying and Yan, Xu and Zhang, Jiacheng and Qiu, Weichao and Bai, Dongfeng and Liu, Bingbing and Cui, Shuguang and Li, Zhen},
  journal={arXiv preprint arXiv:2412.13772},
  year={2024}
}

@article{ArXiv2026_OccSim,
  title={OccSim: Multi-kilometer Simulation with Long-horizon Occupancy World Models},
  author={Liu, Tianran and Zhao, Shengwen and Pourkeshavarz, Mozhgan and Li, Weican and Rhinehart, Nicholas},
  journal={arXiv preprint arXiv:2603.28887},
  year={2026}
}

@inproceedings{CVPR2025_DrivingSphere,
  title={Drivingsphere: Building a high-fidelity 4d world for closed-loop simulation},
  author={Yan, Tianyi and Wu, Dongming and Han, Wencheng and Jiang, Junpeng and Zhou, Xia and Zhan, Kun and Xu, Cheng-zhong and Shen, Jianbing},
  booktitle={CVPR},
  pages={27531--27541},
  year={2025}
}

@inproceedings{CVPR2023_UniAD,
  title={Planning-oriented autonomous driving},
  author={Hu, Yihan and Yang, Jiazhi and Chen, Li and Li, Keyu and Sima, Chonghao and Zhu, Xizhou and Chai, Siqi and Du, Senyao and Lin, Tianwei and Wang, Wenhai and others},
  booktitle={CVPR},
  pages={17853--17862},
  year={2023}
}

@inproceedings{ECCV22_STP3,
  title={St-p3: End-to-end vision-based autonomous driving via spatial-temporal feature learning},
  author={Hu, Shengchao and Chen, Li and Wu, Penghao and Li, Hongyang and Yan, Junchi and Tao, Dacheng},
  booktitle={ECCV},
  pages={533--549},
  year={2022}
}

@inproceedings{ICLR26_VADV2,
  title={VADv2: End-to-end vectorized autonomous driving via probabilistic planning},
  author={Jiang, Bo and Chen, Shaoyu and Gao, Hao and Liao, Bencheng and Zhang, Qian and Liu, Wenyu and Wang, Xinggang},
  booktitle={ICLR},
  pages={68886--68900},
  year={2026}
}

@article{TIP2026_occsora,
  title={Occsora: 4d occupancy generation models as world simulators for autonomous driving},
  author={Wang, Lening and Zheng, Wenzhao and Ren, Yilong and Jiang, Han and Cui, Zhiyong and Yu, Haiyang and Lu, Jiwen},
  journal={IEEE Transactions on Image Processing},
  pages={4947--4960},
  year={2026}
}

@article{Arxiv2024_occllama,
  title={Occllama: An occupancy-language-action generative world model for autonomous driving},
  author={Wei, Julong and Yuan, Shanshuai and Li, Pengfei and Hu, Qingda and Gan, Zhongxue and Ding, Wenchao},
  journal={arXiv preprint arXiv:2409.03272},
  year={2024}
}

@ARTICLE{RAL2026_OccTENS,
  author={Jin, Bu and Gu, Songen and Hu, Xiaotao and Zheng, Yupeng and Guo, Xiaoyang and Zhang, Qian and Long, Xiaoxiao and Yin, Wei},
  journal={IEEE Robotics and Automation Letters}, 
  title={OccTENS: 3D Occupancy World Model via Temporal Next-Scale Prediction}, 
  year={2026},
  pages={3566-3573},
}

@article{ArXiv2024_DOME,
  title={DOME: Taming diffusion model into high-fidelity controllable occupancy world model},
  author={Gu, Songen and Yin, Wei and Jin, Bu and Guo, Xiaoyang and Wang, Junming and Li, Haodong and Zhang, Qian and Long, Xiaoxiao},
  journal={arXiv preprint arXiv:2410.10429},
  year={2024}
}

@inproceedings{CVPR2024_uno,
  title={Uno: Unsupervised occupancy fields for perception and forecasting},
  author={Agro, Ben and Sykora, Quinlan and Casas, Sergio and Gilles, Thomas and Urtasun, Raquel},
  booktitle={CVPR},
  pages={14487--14496},
  year={2024}
}

@inproceedings{CVPR2023_implicitO,
  title={Implicit occupancy flow fields for perception and prediction in self-driving},
  author={Agro, Ben and Sykora, Quinlan and Casas, Sergio and Urtasun, Raquel},
  booktitle={CVPR},
  pages={1379--1388},
  year={2023}
}

@article{RAL2022_OFF,
  title={Occupancy flow fields for motion forecasting in autonomous driving},
  author={Mahjourian, Reza and Kim, Jinkyu and Chai, Yuning and Tan, Mingxing and Sapp, Ben and Anguelov, Dragomir},
  journal={IEEE Robotics and Automation Letters},
  pages={5639--5646},
  year={2022}
}

@article{NeurIPS2023_occ3d,
  title={Occ3d: A large-scale 3d occupancy prediction benchmark for autonomous driving},
  author={Tian, Xiaoyu and Jiang, Tao and Yun, Longfei and Mao, Yucheng and Yang, Huitong and Wang, Yue and Wang, Yilun and Zhao, Hang},
  journal={NeurIPS},
  pages={64318--64330},
  year={2023}
}

@inproceedings{ICCV2025_uniocc,
  title={Uniocc: A unified benchmark for occupancy forecasting and prediction in autonomous driving},
  author={Wang, Yuping and Huang, Xiangyu and Sun, Xiaokang and Yan, Mingxuan and Xing, Shuo and Tu, Zhengzhong and Li, Jiachen},
  booktitle={ICCV},
  pages={25560--25570},
  year={2025}
}

@inproceedings{CVPR2017_FPN,
  title={Feature pyramid networks for object detection},
  author={Lin, Tsung-Yi and Doll{\'a}r, Piotr and Girshick, Ross and He, Kaiming and Hariharan, Bharath and Belongie, Serge},
  booktitle={CVPR},
  pages={936--944},
  year={2017}
}

@inproceedings{CVPR2016_ResNet,
  title={Deep residual learning for image recognition},
  author={He, Kaiming and Zhang, Xiangyu and Ren, Shaoqing and Sun, Jian},
  booktitle={CVPR},
  pages={770--778},
  year={2016}
}

@inproceedings{ICCV2021_crossvit,
  title={Crossvit: Cross-attention multi-scale vision transformer for image classification},
  author={Chen, Chun-Fu Richard and Fan, Quanfu and Panda, Rameswar},
  booktitle={ICCV},
  pages={347--356},
  year={2021}
}

@inproceedings{EMNLP2014_GRU,
  title     = {Learning Phrase Representations using {RNN} Encoder--Decoder for Statistical Machine Translation},
  author    = {Cho, Kyunghyun and van Merri{\"e}nboer, Bart and
               Gulcehre, Caglar and Bahdanau, Dzmitry and
               Bougares, Fethi and Schwenk, Holger and Bengio, Yoshua},
  booktitle = {Proceedings of the 2014 Conference on Empirical Methods in Natural Language Processing},
  pages     = {1724--1734},
  year      = {2014}
}

@INPROCEEDINGS{ICRA2025_Renderworld,
  author={Yan, Ziyang and Dong, Wenzhen and Shao, Yihua and Lu, Yuhang and Liu, Haiyang and Liu, Jingwen and Wang, Haozhe and Wang, Zhe and Wang, Yan and Remondino, Fabio and Ma, Yuexin},
  booktitle={ICRA}, 
  title={Renderworld: World Model with Self-Supervised 3D Label}, 
  year={2025},
  pages={6063-6070}
  }

@inproceedings{ICLR2025_Preworld,
  title={Semi-supervised vision-centric 3d occupancy world model for autonomous driving},
  author={Li, Xiang and Li, Pengfei and Zheng, Yupeng and Sun, Wei and Wang, Yan and others},
  booktitle={ICLR},
  pages={62563--62580},
  year={2025}
}

@inproceedings{CVPR2025_Uniscene,
  title={Uniscene: Unified occupancy-centric driving scene generation},
  author={Li, Bohan and Guo, Jiazhe and Liu, Hongsi and Zou, Yingshuang and Ding, Yikang and Chen, Xiwu and Zhu, Hu and Tan, Feiyang and Zhang, Chi and Wang, Tiancai and others},
  booktitle={CVPR},
  pages={11971--11981},
  year={2025}
}

@article{NIPS23_Occ3D,
  title={Occ3d: A large-scale 3d occupancy prediction benchmark for autonomous driving},
  author={Tian, Xiaoyu and Jiang, Tao and Yun, Longfei and Mao, Yucheng and Yang, Huitong and Wang, Yue and Wang, Yilun and Zhao, Hang},
  journal={NeurIPS},
  pages={64318--64330},
  year={2023}
}

@inproceedings{CVPR2020_Waymo,
  title={Scalability in perception for autonomous driving: Waymo open dataset},
  author={Sun, Pei and Kretzschmar, Henrik and Dotiwalla, Xerxes and Chouard, Aurelien and Patnaik, Vijaysai and Tsui, Paul and Guo, James and Zhou, Yin and Chai, Yuning and Caine, Benjamin and others},
  booktitle={CVPR},
  pages={2443--2451},
  year={2020}
}

@article{NeurIPS2019_pytorch,
  title={Pytorch: An imperative style, high-performance deep learning library},
  author={Paszke, Adam and Gross, Sam and Massa, Francisco and Lerer, Adam and Bradbury, James and Chanan, Gregory and Killeen, Trevor and Lin, Zeming and Gimelshein, Natalia and Antiga, Luca and others},
  journal={NeurIPS},
  year={2019}
}

@article{arXiv2017_AdamW,
  title={Decoupled weight decay regularization},
  author={Loshchilov, Ilya and Hutter, Frank},
  journal={arXiv preprint arXiv:1711.05101},
  year={2017}
}

@inproceedings{
ICLR2017_Cosine,
title={{SGDR}: Stochastic Gradient Descent with Warm Restarts},
author={Ilya Loshchilov and Frank Hutter},
booktitle={ICLR},
year={2017}
}

@INPROCEEDINGS{CVPR2025_STCOcc,
  author={Liao, Zhimin and Wei, Ping and Chen, Shuaijia and Wang, Haoxuan and Ren, Ziyang},
  booktitle={CVPR}, 
  title={STCOcc: Sparse Spatial-Temporal Cascade Renovation for 3D Occupancy and Scene Flow Prediction}, 
  year={2025},
  pages={1516-1526},
}

@inproceedings{ICCV2025_ALOcc,
  title={Alocc: Adaptive lifting-based 3d semantic occupancy and cost volume-based flow predictions},
  author={Chen, Dubing and Fang, Jin and Han, Wencheng and Cheng, Xinjing and Yin, Junbo and Xu, Chengzhong and Khan, Fahad Shahbaz and Shen, Jianbing},
  booktitle={ICCV},
  pages={4156--4166},
  year={2025}
}

@inproceedings{CVPR2023_unisim,
  title={Unisim: A neural closed-loop sensor simulator},
  author={Yang, Ze and Chen, Yun and Wang, Jingkang and Manivasagam, Sivabalan and Ma, Wei-Chiu and Yang, Anqi Joyce and Urtasun, Raquel},
  booktitle={CVPR},
  pages={1389--1399},
  year={2023}
}

@inproceedings{eccv2024_neuroncap,
  title={Neuroncap: Photorealistic closed-loop safety testing for autonomous driving},
  author={Ljungbergh, William and Tonderski, Adam and Johnander, Joakim and Caesar, Holger and {\AA}str{\"o}m, Kalle and Felsberg, Michael and Petersson, Christoffer},
  booktitle={ECCV},
  pages={161--177},
  year={2024}
}

@inproceedings{ICRA2025_occLLM,
  title={Occ-llm: Enhancing autonomous driving with occupancy-based large language models},
  author={Xu, Tianshuo and Lu, Hao and Yan, Xu and Cai, Yingjie and Liu, Bingbing and Chen, Yingcong},
  booktitle={ICRA},
  pages={8434--8441},
  year={2025}
}

@article{SPL2026_cascadeocc,
  title={CascadeOcc: Rethinking 3D Occupancy World Models With Cascaded VQ Representations},
  author={Hwang, Kyumin and Choi, Wonhyeok and Kim, Jaeyeul and Park, Jihun and Park, Daehee and Im, Sunghoon},
  journal={IEEE Signal Processing Letters},
  pages={1506--1510},
  year={2026}
}

@inproceedings{CVPR2024_cam4docc,
  title={Cam4docc: Benchmark for camera-only 4d occupancy forecasting in autonomous driving applications},
  author={Ma, Junyi and Chen, Xieyuanli and Huang, Jiawei and Xu, Jingyi and Luo, Zhen and Xu, Jintao and Gu, Weihao and Ai, Rui and Wang, Hesheng},
  booktitle={CVPR},
  pages={21486--21495},
  year={2024}
}

@inproceedings{CVPR2025_EfficientOCF,
  title={Spatiotemporal decoupling for efficient vision-based occupancy forecasting},
  author={Xu, Jingyi and Chen, Xieyuanli and Ma, Junyi and Huang, Jiawei and Xu, Jintao and Wang, Yue and Pei, Ling},
  booktitle={CVPR},
  pages={22338--22347},
  year={2025}
}

@article{arXiv24_d2world,
  title={{D$^{2}$-World}: An Efficient World Model through Decoupled Dynamic Flow},
  author={Zhang, Haiming and Yan, Xu and Xue, Ying and Guo, Zixuan and Cui, Shuguang and Li, Zhen and Liu, Bingbing},
  journal={arXiv preprint arXiv:2411.17027},
  year={2024}
}

@article{arXiv2022_bevdet4d,
  title={BEVDet4D: Exploit Temporal Cues in Multi-camera 3D Object Detection},
  author={Huang, Junjie and Huang, Guan},
  journal={arXiv preprint arXiv:2203.17054},
  year={2022}
}

@article{arXiv2023_fbocc,
    title={FB-OCC: 3D Occupancy Prediction based on Forward-Backward View Transformation}, 
author={Zhiqi Li and Zhiding Yu and David Austin and Mingsheng Fang and Shiyi Lan and Jan Kautz and Jose M. Alvarez},
  journal={arXiv preprint arXiv:2307.01492},
  year={2023}
}
}

\clearpage
\setcounter{page}{1}
\maketitlesupplementary

\section{Instance Structure and Recovery Metrics}
\label{supp:ISR}

\paragraph{Boundedness.}
For GT instance $i$, let $G_i$ denote its reference voxel
set and $|G_i|$ its size.
We partition $G_i$ into 26-connected components
$G_{i\ell}$, where $\ell$ indexes the GT components.
Within $G_{i\ell}$, let $h_{i\ell k}$ denote the number
of voxels in the $k$-th 26-connected fragment of correctly
recovered voxels.
Define
\begin{equation}
s_{i\ell}=\sum_k h_{i\ell k},
\qquad
Q_{i\ell}=\sum_k h_{i\ell k}^{2},
\end{equation}
where $s_{i\ell}$ is the total number of correctly
recovered voxels in $G_{i\ell}$ and $Q_{i\ell}$ is the
sum of squared fragment sizes.
The instance coverage is
$C_i=\sum_\ell s_{i\ell}/|G_i|$.
For a connectivity weight $0\le\lambda\le0.5$,
Connected Recovery is defined as
\begin{equation}
\mathrm{CR}_i
=
(1-\lambda)C_i
+
\frac{\lambda}{|G_i|}
\sum_{\ell:s_{i\ell}>0}
\frac{Q_{i\ell}}{s_{i\ell}}.
\end{equation}
Since fragment sizes are nonnegative,
\begin{equation}
0\le Q_{i\ell}
\le
\left(\sum_k h_{i\ell k}\right)^2
=s_{i\ell}^{2}.
\end{equation}
Thus, $0\le Q_{i\ell}/s_{i\ell}\le s_{i\ell}$
whenever $s_{i\ell}>0$, yielding
\begin{equation}
\begin{aligned}
0
&\le (1-\lambda)C_i
\le \mathrm{CR}_i \\
&\le (1-\lambda)C_i
+\frac{\lambda}{|G_i|}\sum_\ell s_{i\ell}
=C_i
\le1.
\end{aligned}
\end{equation}
Therefore, CR is bounded between zero and the instance
coverage, with
$\tfrac{1}{2}C_i\le\mathrm{CR}_i\le C_i$
when $\lambda=0.5$.

\paragraph{Single-voxel increment.}
We consider adding one correctly recovered voxel while
keeping the GT reference set, adjacency rule, and all
other predictions fixed.
For the affected GT component, abbreviate
$s=s_{i\ell}$ and $Q=Q_{i\ell}$.
Let $q$ denote the number of existing recovered fragments
connected by the new voxel, and let $a_j$ denote the size
of the $j$-th such fragment, for $j=1,\ldots,q$.
These fragments merge with the new voxel into a single
component.
Writing $\Delta Q$ for the resulting change in $Q$,
we obtain
\begin{equation}
\begin{aligned}
\Delta Q
&=
\left(1+\sum_{j=1}^{q}a_j\right)^2
-\sum_{j=1}^{q}a_j^2 \\
&=
1+2\sum_{j=1}^{q}a_j
+2\sum_{1\le u<v\le q}a_ua_v
\ge1,
\end{aligned}
\end{equation}
where $u$ and $v$ index distinct connected fragments.
An isolated addition corresponds to $q=0$,
for which $\Delta Q=1$.
In either case, the recovered voxel count increases
from $s$ to $s+1$, and the coverage increases by
$1/|G_i|$.

\paragraph{Strict monotonicity.}
Let $\Delta\mathrm{CR}_i$ denote the score after the
addition minus the score before it.
For $s>0$, the affected connectivity term changes
from $Q/s$ to $(Q+\Delta Q)/(s+1)$.
Consequently,
\begin{equation}
\begin{aligned}
|G_i|\Delta\mathrm{CR}_i
&=
(1-\lambda)
+\lambda\left(
\frac{Q+\Delta Q}{s+1}-\frac{Q}{s}
\right) \\
&=
(1-\lambda)
+\lambda\frac{s\Delta Q-Q}{s(s+1)} \\
&\ge
(1-\lambda)
+\lambda\frac{s-s^2}{s(s+1)} \\
&=
1-2\lambda+\frac{2\lambda}{s+1} \\
&\ge
\frac{1}{s+1}>0.
\end{aligned}
\end{equation}
The first inequality follows from
$\Delta Q\ge1$ and $Q\le s^2$.
The last follows from
\begin{equation}
1-2\lambda+\frac{2\lambda}{s+1}
-\frac{1}{s+1}
=
\frac{s(1-2\lambda)}{s+1}
\ge0.
\end{equation}
For $s=0$, the new voxel forms a singleton, giving
$\Delta\mathrm{CR}_i=1/|G_i|>0$.
Hence, adding a correctly recovered voxel strictly
increases CR, even when it forms an isolated fragment.
Conversely, removing correctly recovered voxels
strictly decreases CR under the same fixed reference
and adjacency rule.

These properties ensure that CR accounts for fragmentation
while consistently rewarding additional correct recovery.
We choose $\lambda=0.5$, the largest connectivity weight
that guarantees this monotonicity for arbitrary instance
sizes.
Indeed, adding an isolated correct voxel to a GT component
whose recovered voxels form a single fragment of size $s$
gives
$|G_i|\Delta\mathrm{CR}_i
=[1+s(1-2\lambda)]/(s+1)$.
For any $\lambda>0.5$, this quantity becomes negative
when $s>1/(2\lambda-1)$.

\begin{table}[t]
    \centering
    \scriptsize
    \caption{Effect of the number of refinement rounds.}
    \label{tab:refinement_rounds}
    \setlength{\tabcolsep}{4pt}
    \begin{tabular}{lccccc}
        \toprule
        Rounds & mIoU & IoU & Actor mIoU & CR & SR \\
        \midrule
        1 & 52.81 & 64.50 & 45.22 & 65.65 & 50.04 \\
        2 & \textbf{52.99} & 64.43 & 45.37 & \textbf{65.69} & 50.31 \\
        3 & 52.91 & \textbf{64.53} & \textbf{45.43} & 64.94 & \textbf{50.85} \\
        \bottomrule
    \end{tabular}
\end{table}

\section{Experimental Setup}
\label{supp:ExpSetup}
\noindent
\textbf{Dataset.} We conduct experiments on Occ3D-nuScenes~\cite{NIPS23_Occ3D}, which augments nuScenes with dense semantic occupancy annotations, using 700 scenes for training and 150 for validation.
Each frame contains 17 semantic classes and an additional empty
class, represented on a $200\times200\times16$ voxel grid with
a resolution of $0.4\,\mathrm{m}$ along each axis.
The grid covers $[-40,40]\times[-40,40]\times[-1,5.4]\,\mathrm{m}$
in the ego coordinate frame. To assess cross-dataset generalization, we further evaluate the nuScenes-trained model on the 202 validation scenes of
Occ3D-Waymo~\cite{CVPR2020_Waymo} without fine-tuning.

\noindent
\textbf{Evaluation metrics.}
We evaluate geometric occupancy accuracy using IoU, which treats
all occupied voxels as a single foreground class, and semantic
occupancy accuracy using mIoU over non-empty semantic classes.
We additionally report DmIoU over the eight movable-object
classes to assess forecasting performance on these categories.
To evaluate instance structure, we use the proposed Connected
Recovery (CR) and Separated Recovery (SR) metrics
(Sec.~\ref{sec:ISR}), which measure recovery together with
within-instance connectivity and between-instance separation,
respectively.
For the standard forecasting setting, we report results over
the 1s, 2s, and 3s intervals, with Avg.\ denoting their mean.

\noindent
\textbf{Implementation details.}
GraphWorld is implemented in PyTorch~\cite{NeurIPS2019_pytorch} and trained on eight NVIDIA V100 GPUs with a total batch size of 8.
For the standard forecasting setting, we use four historical
occupancy frames ($N_h=4$) sampled at 2 Hz to predict the next
six frames ($N_f=6$), covering a 3s future horizon.
The encoder extracts BEV features at resolutions of
$50\times50$, $100\times100$, and $200\times200$.
IMRU uses 128-dimensional node states and performs
$R=3$ refinement rounds.
We train the model for 50 epochs using AdamW~\cite{arXiv2017_AdamW} with a weight decay of $0.01$. The learning rate increases to $10^{-3}$ during the first epoch and subsequently decays to zero with a cosine schedule~\cite{ICLR2017_Cosine}.

\section{More Experiment}
\label{supp:Abla}
\textbf{Effect of the number of inference rounds.}
We investigate the effect of the number of graph inference
rounds, as shown in Table~\ref{tab:refinement_rounds}.
Increasing the number of rounds from one to two improves
mIoU from 52.81\% to 52.99\%, while Actor mIoU and CS
also increase.
A third round achieves the highest IoU, Actor mIoU,
and SR, reaching 64.53\%, 45.43\%, and 50.85\%,
respectively, although mIoU and SR are lower than
those obtained with two rounds.
These results suggest that additional motion--association
updates benefit actor forecasting and instance separation,
but do not improve all metrics uniformly.
We adopt three rounds in the full model to favor
these aspects while maintaining comparable overall
semantic forecasting accuracy.

\section{Limitation.}
GraphWorld remains dependent on the accuracy of input
occupancy and ego trajectories, as errors in these inputs
can propagate into graph construction and future predictions.
Its planar rigid motion formulation may also limit the
modeling of non-rigid deformation and out-of-plane motion,
while incorrect instance grouping can affect geometry
transport.
Furthermore, long-horizon autoregressive forecasting
remains susceptible to error accumulation when previous
predictions are reused as historical inputs.
These limitations motivate future work on uncertainty-aware
graph updates and more flexible motion representations.

\section{More Qualitative Evaluation}
\label{supp:QualEva}
\begin{figure*}[t]
    \centering
    \includegraphics[width=0.9\textwidth]{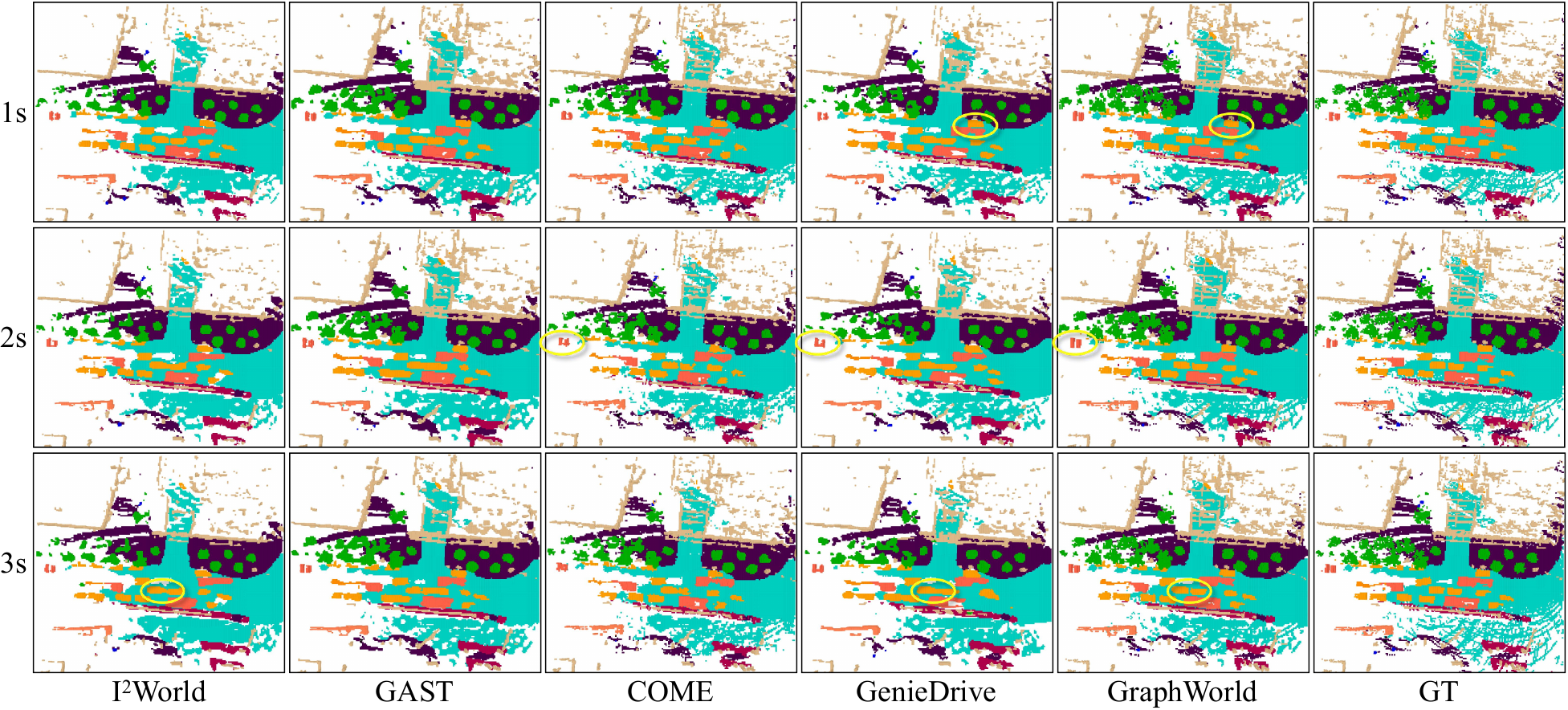} \\
    \includegraphics[width=0.9\textwidth]{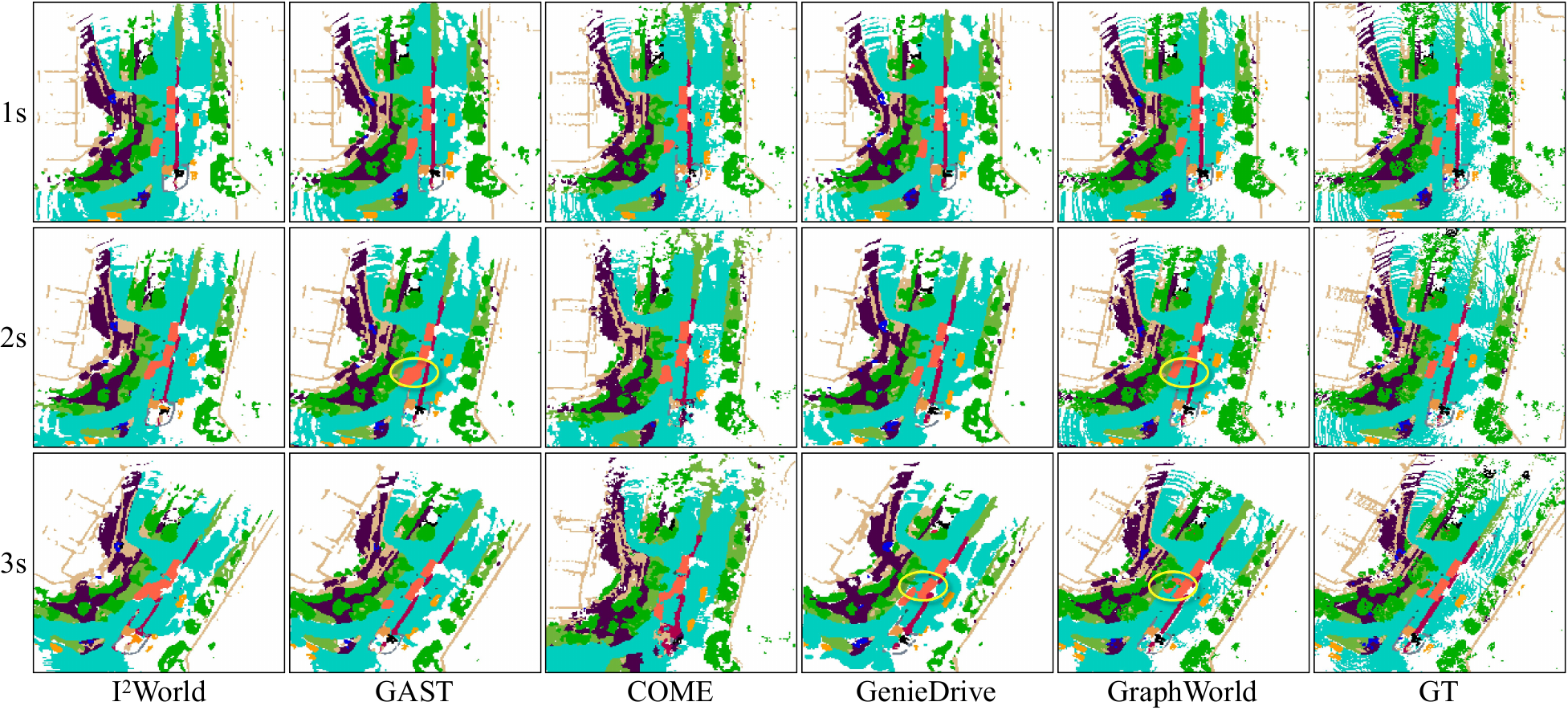}\\
    \includegraphics[width=0.9\textwidth]{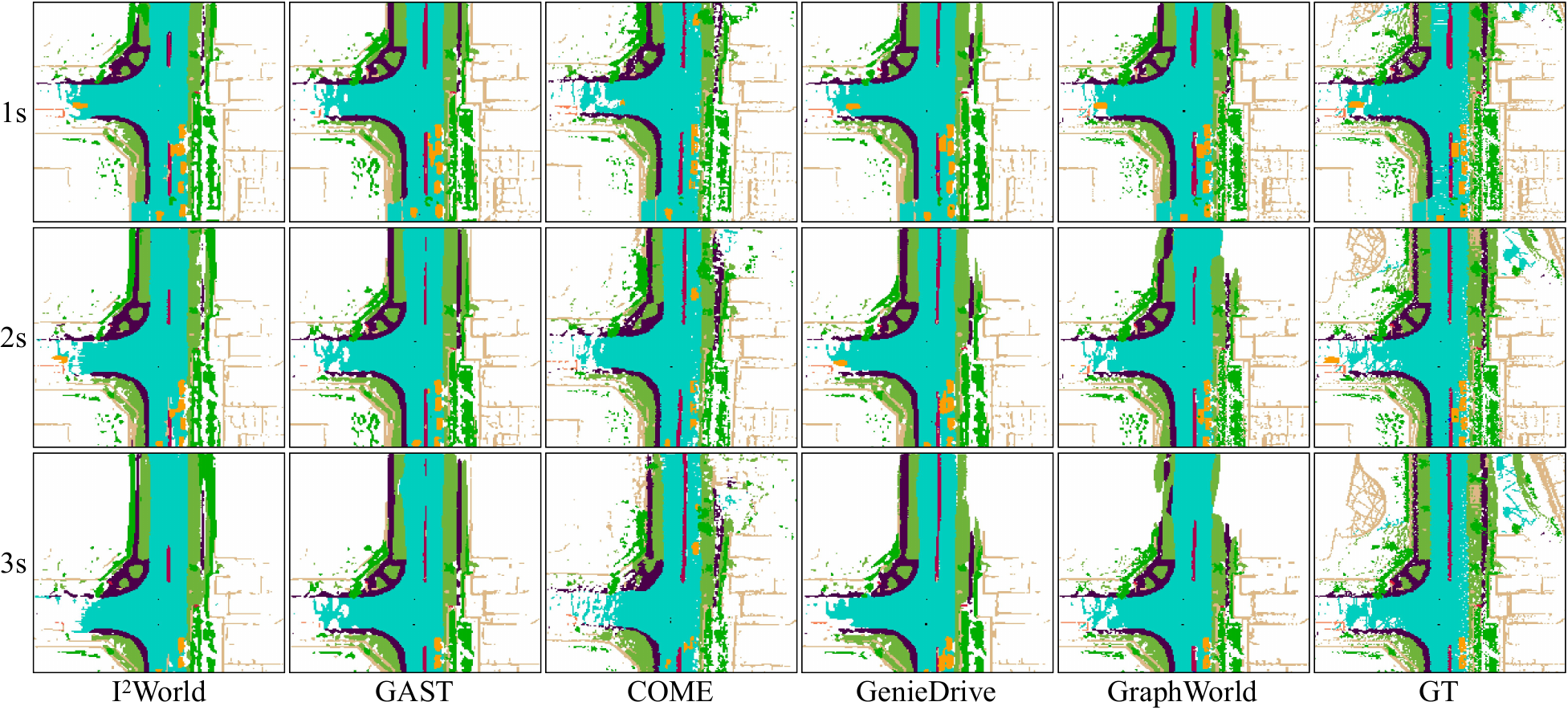}
    \caption{3s Qualitative results of GraphWorld on Occ3D-nuScenes.}
    \label{fig:SampleVision1}
\end{figure*}

\begin{figure*}[t]
    \centering
    \includegraphics[width=0.9\textwidth]{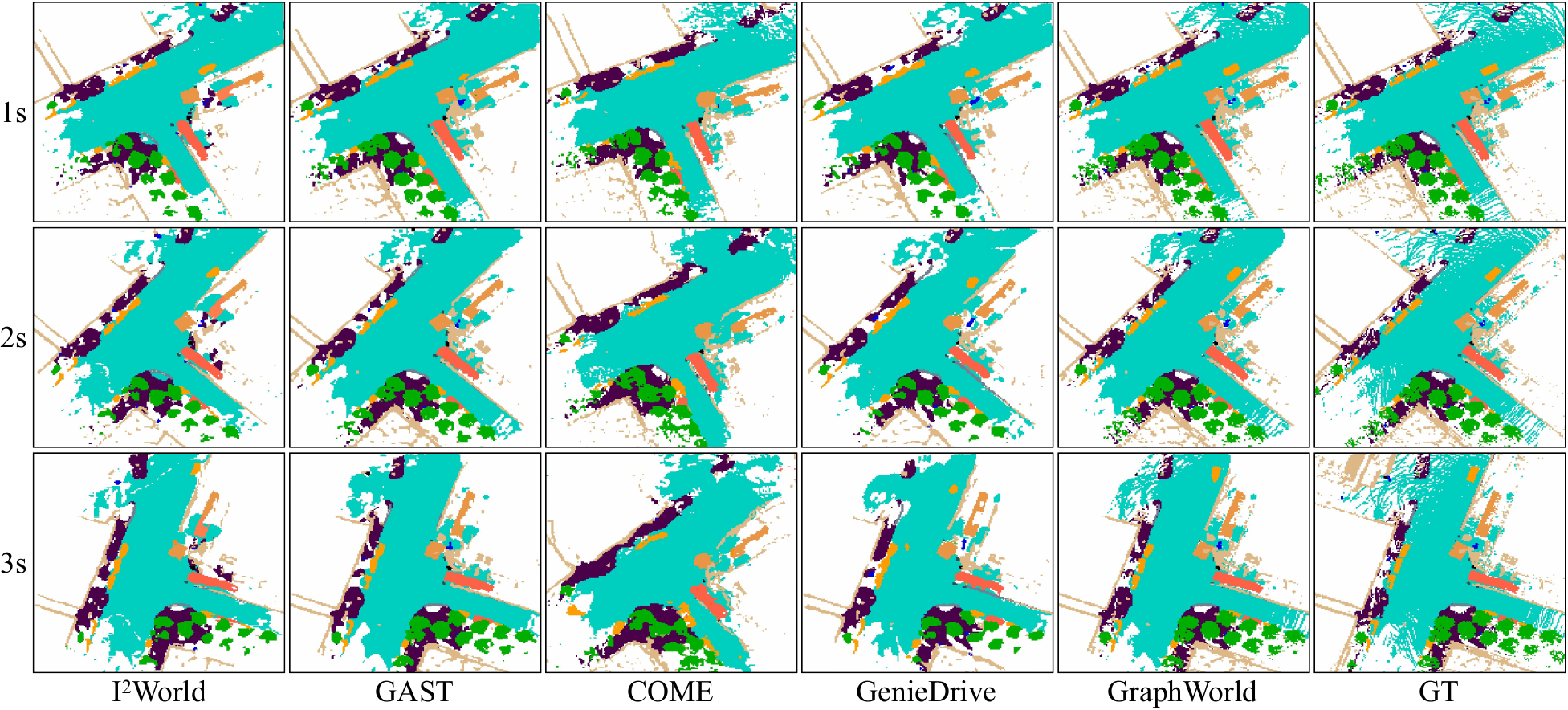} \\
    \includegraphics[width=0.9\textwidth]{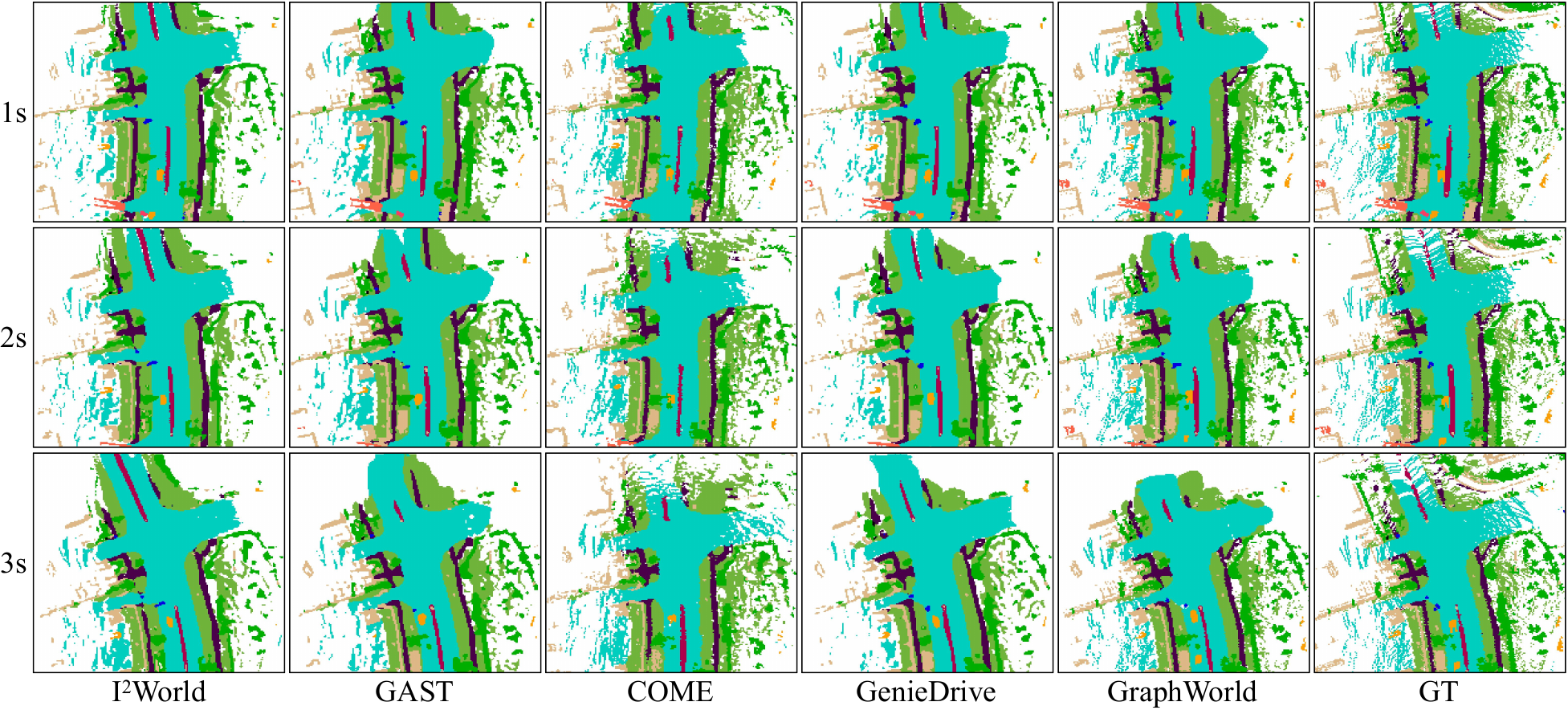}\\
    \includegraphics[width=0.9\textwidth]{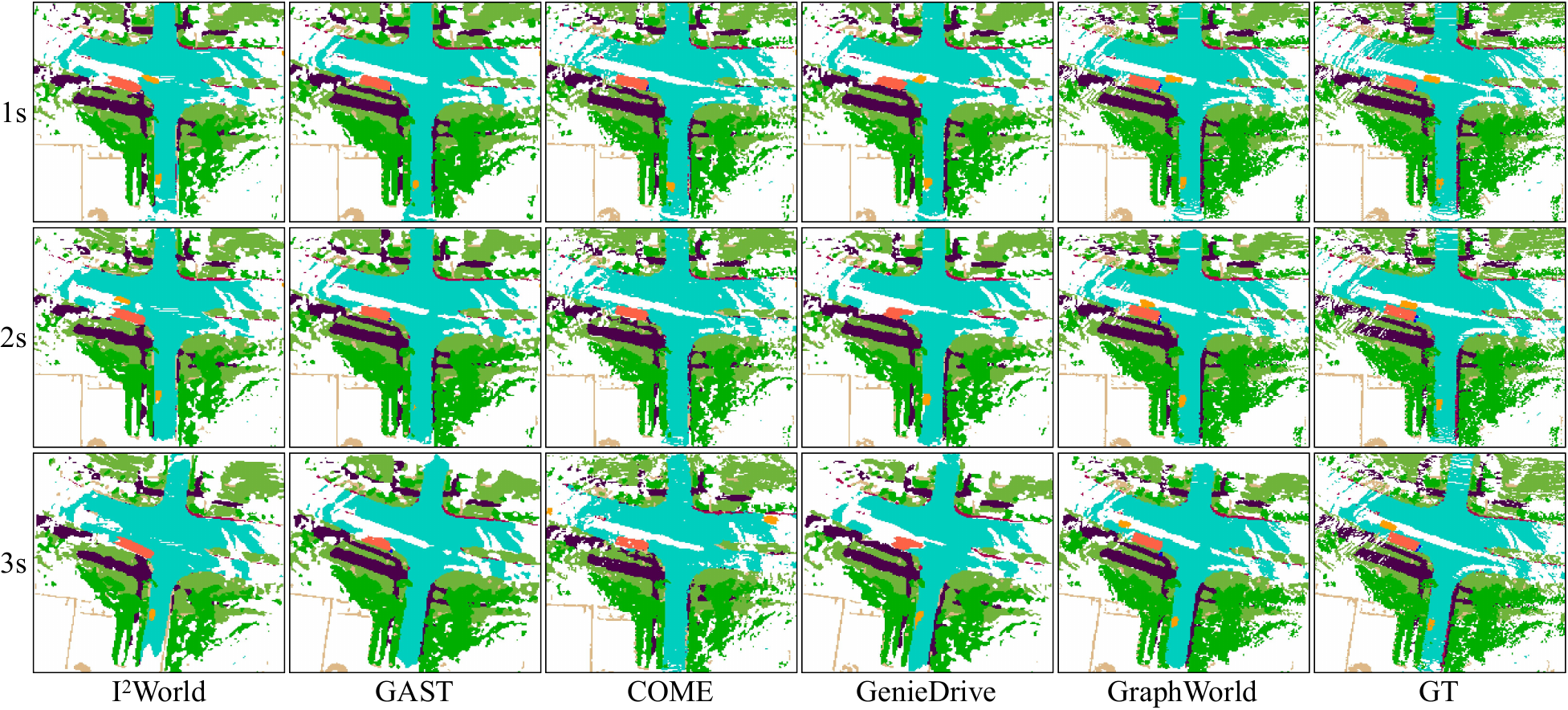}
    \caption{3s Qualitative results of GraphWorld on Occ3D-nuScenes.}
    \label{fig:SampleVision2}
\end{figure*}

\begin{figure*}[t]
    \centering
    \includegraphics[width=0.85\textwidth]{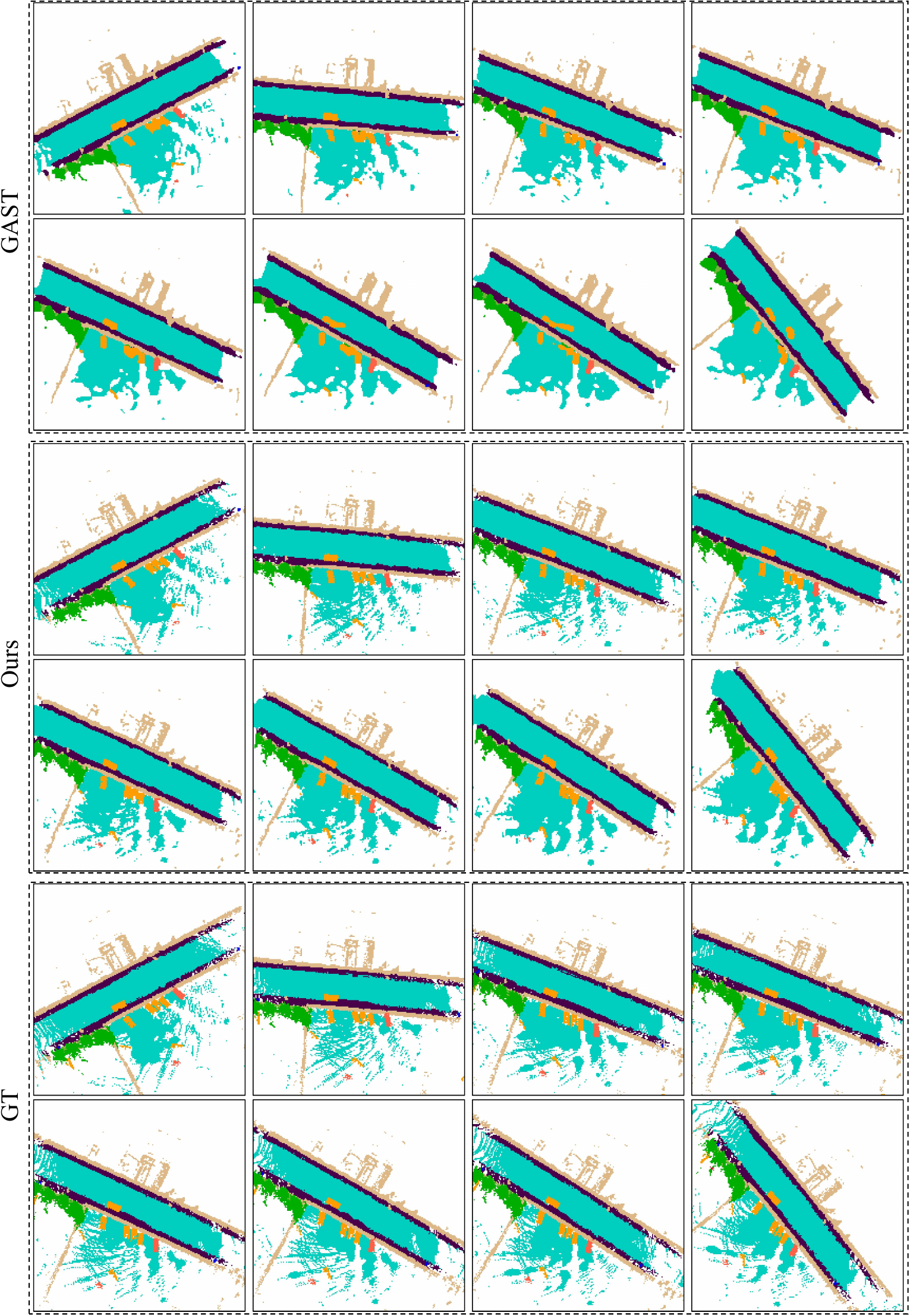}
    \caption{8s Qualitative results of GraphWorld on Occ3D-nuScenes.}
    \label{fig:SampleVision3}
\end{figure*}

\begin{figure*}[t]
    \centering
    \includegraphics[width=0.85\textwidth]{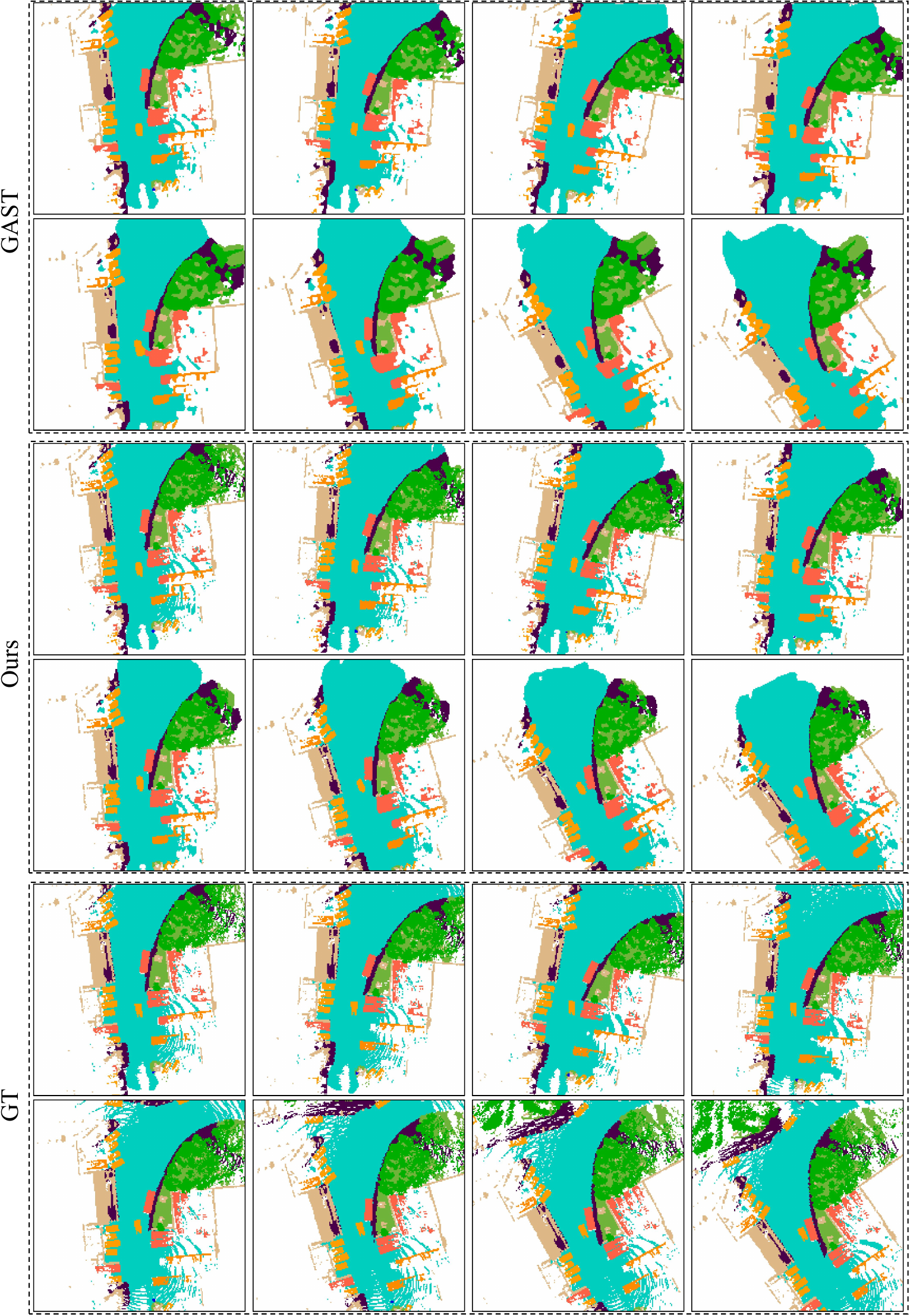}
    \caption{8s Qualitative results of GraphWorld on Occ3D-nuScenes.}
    \label{fig:SampleVision4}
\end{figure*}

\begin{figure*}[t]
    \centering
    \includegraphics[width=0.85\textwidth]{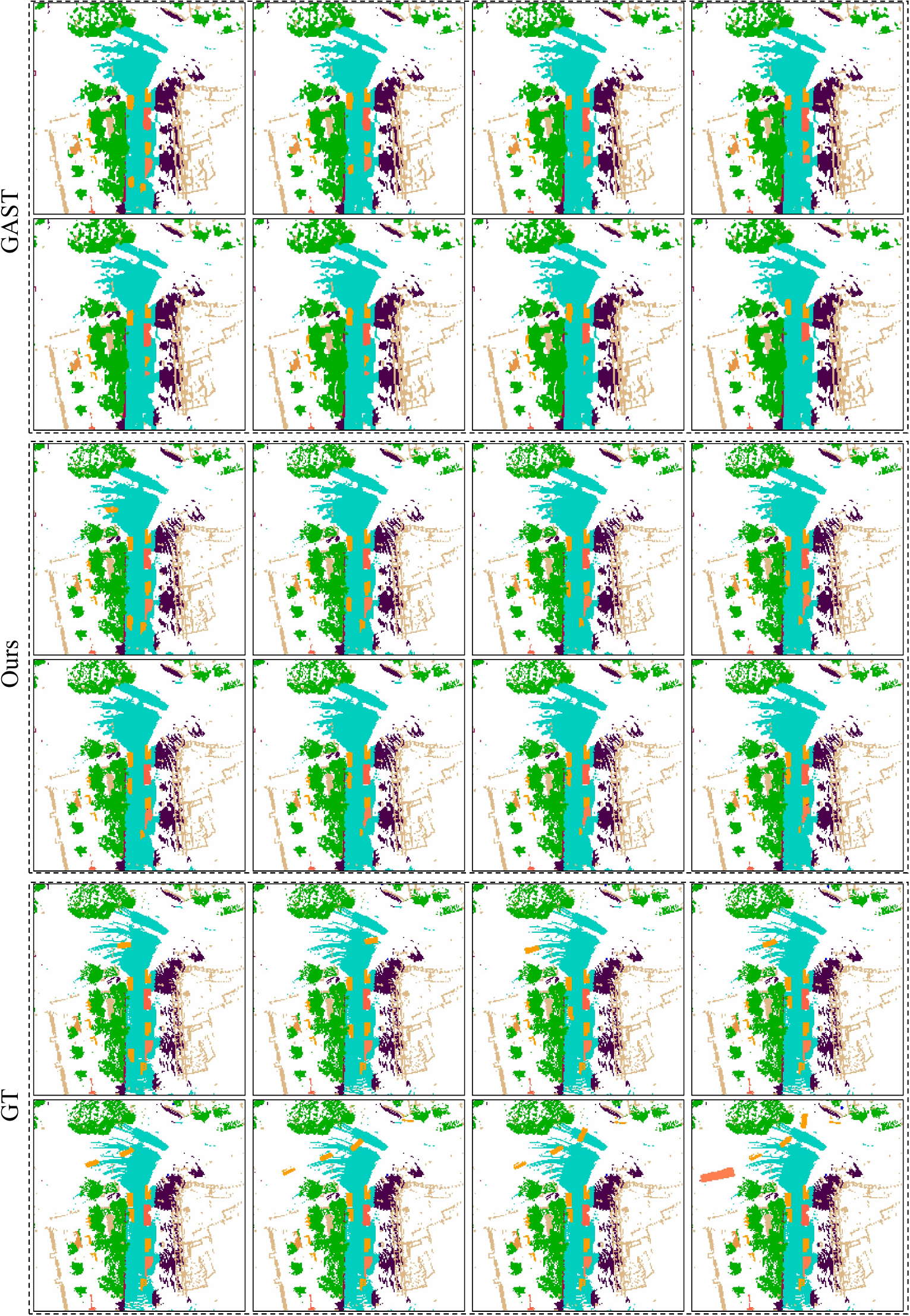}
    \caption{8s Qualitative results of GraphWorld on Occ3D-nuScenes.}
    \label{fig:SampleVision5}
\end{figure*}

We present additional qualitative results in Fig.~\ref{fig:SampleVision1}, Fig.~\ref{fig:SampleVision2}, Fig.~\ref{fig:SampleVision3}, Fig.~\ref{fig:SampleVision4} and Fig.~\ref{fig:SampleVision5}.

\end{document}